\documentclass[10pt,twocolumn,letterpaper]{article}

\usepackage[pagenumbers]{cvpr}

\usepackage{colortbl,tabularx}
\definecolor{rosettabg}{HTML}{EEF4FF}
\definecolor{refgray}{HTML}{7A828E}
\definecolor{slateheader}{HTML}{64748B}

\newcommand{\revisioncolor}{}
\DeclareRobustCommand{\revision}[1]{{\revisioncolor #1}}
\newenvironment{revisionblock}{\begingroup\revisioncolor}{\par\endgroup}

\usepackage{amsmath}
\usepackage{amssymb}
\usepackage{booktabs}
\usepackage{multirow}

\newcommand{\problem}{Natural Language Readout}
\newcommand{\acronym}{NLR}
\newcommand{\method}{Rosetta}

\definecolor{cvprblue}{rgb}{0.21,0.49,0.74}
\usepackage[pagebackref,breaklinks,colorlinks,allcolors=cvprblue]{hyperref}

\title{Rosetta: Natural Language Readout of Vision Specialists}

\author{%
  Zirui Zhang\textsuperscript{1,2}\quad
  Chengzhi Mao\textsuperscript{1}\quad
  Wen-Sheng Chu\textsuperscript{2}\quad
  Yaojie Liu\textsuperscript{2}\quad
  Ahmed Abdelkader\textsuperscript{2}\\[4pt]
  \textsuperscript{1}Rutgers University\qquad \textsuperscript{2}Google\\[3pt]
  {\small Project page: \url{https://rosetta-nlr.github.io/}}
}

\begin{document}
\maketitle
\begin{abstract}
Specialist vision models are trained to discover robust patterns and decision rules, often surpassing both human experts and frontier models.
How can we extract this knowledge, obtained purely through end-to-end training, to empower agentic workflows and unlock scientific advances?
Motivated by this question, we define natural language readout (NLR) as the problem of adapting a frozen vision-language model (VLM) as a faithful cross-modal interface to a frozen vision specialist.
We tackle the challenge of neural translation with no ground-truth by treating specialist activations as inscriptions on a Rosetta stone and employing image editing prompts to curate the necessary parallel text.
Our proposed \emph{Rosetta} framework trains an adapter from specialist activations to VLM visual tokens, enabling natural language readout of specialist decisions and relevant image features.
Across natural, synthetic, and clinical benchmarks, Rosetta outperforms DeViL on decision readout with gains up to +15 percentage points on iNaturalist, with ablations confirming the efficacy of both the training and data curation strategies.  On NIH ChestX-ray14, Rosetta boosts feature-diagnosis accuracy by up to 2.13$\times$ compared to TEXTER.  On decision-preserving image pairs, Rosetta outperforms both baselines in 10/12 cases, reducing fabrications by 33\% on average. Notably, bridging a compact NIH specialist lets off-the-shelf Qwen2.5-VL-3B surpass domain-pretrained medical VLMs on NIH feature diagnosis (87\% vs.\ 45\%) and transfer zero-shot to MIMIC-CXR at 94\% decision readout and 4.8\% fabrication, without medical reader pretraining.
\end{abstract}

\section{Introduction}
\label{sec:intro}

Specialist vision models learn fine-grained visual distinctions through end-to-end training, achieving expert-level performance on narrowly defined tasks such as skin-lesion classification~\cite{esteva2017dermatologist}. While such models are usually treated as prediction tools, their representations may also contain domain knowledge useful for scientific inquiry and agentic workflows. Extracting that knowledge remains challenging because a specialist classifier typically exposes only logits. It can report \emph{what} it predicted, but cannot articulate what its internal state represents or how its decision responds to a controlled change in visual evidence.

General-purpose vision-language models (VLMs) offer the complementary capability: they discuss images and answer diverse questions in natural language~\cite{qwen2025vl,gemma2025gemma3}. Their broad visual knowledge, however, may lack the distinctions required for a specialized domain. These frontier models can only provide their own interpretation of a given image or incorporate coarse labels from specialist tool calls. Gleaning more of the specialist's internal representation is challenging due to misalignment with the VLM's own representation: the two speak different languages.

Post-hoc explanations of vision models evolved from labeling individual neurons~\cite{bau2017network,rosetta_neurons_iccv23} to interactive diagnostics and interventions~\cite{shaham2024maia,chen2025diagnosis}. More recently, powerful LLMs were utilized to map language model activations into natural language~\cite{ghandeharioun2024patchscopes,chen2024selfie,fraser2026nla} and answer questions about their internal states~\cite{pan2024latentqa,karvonen2025oracles,zhao2026uav}. Rather than incorporating interpretability as a training objective~\cite{park2018multimodal,wu2019faithful,kayser2021evil,sammani2022nlxgpt}, we formulate \problem{} (\acronym) as the following question: \textit{Can a frozen VLM provide a faithful natural-language interface to a frozen vision specialist?}

\begin{figure}[t]
  \centering
  \includegraphics[width=\linewidth,trim=75bp 104bp 80bp 59bp,clip]{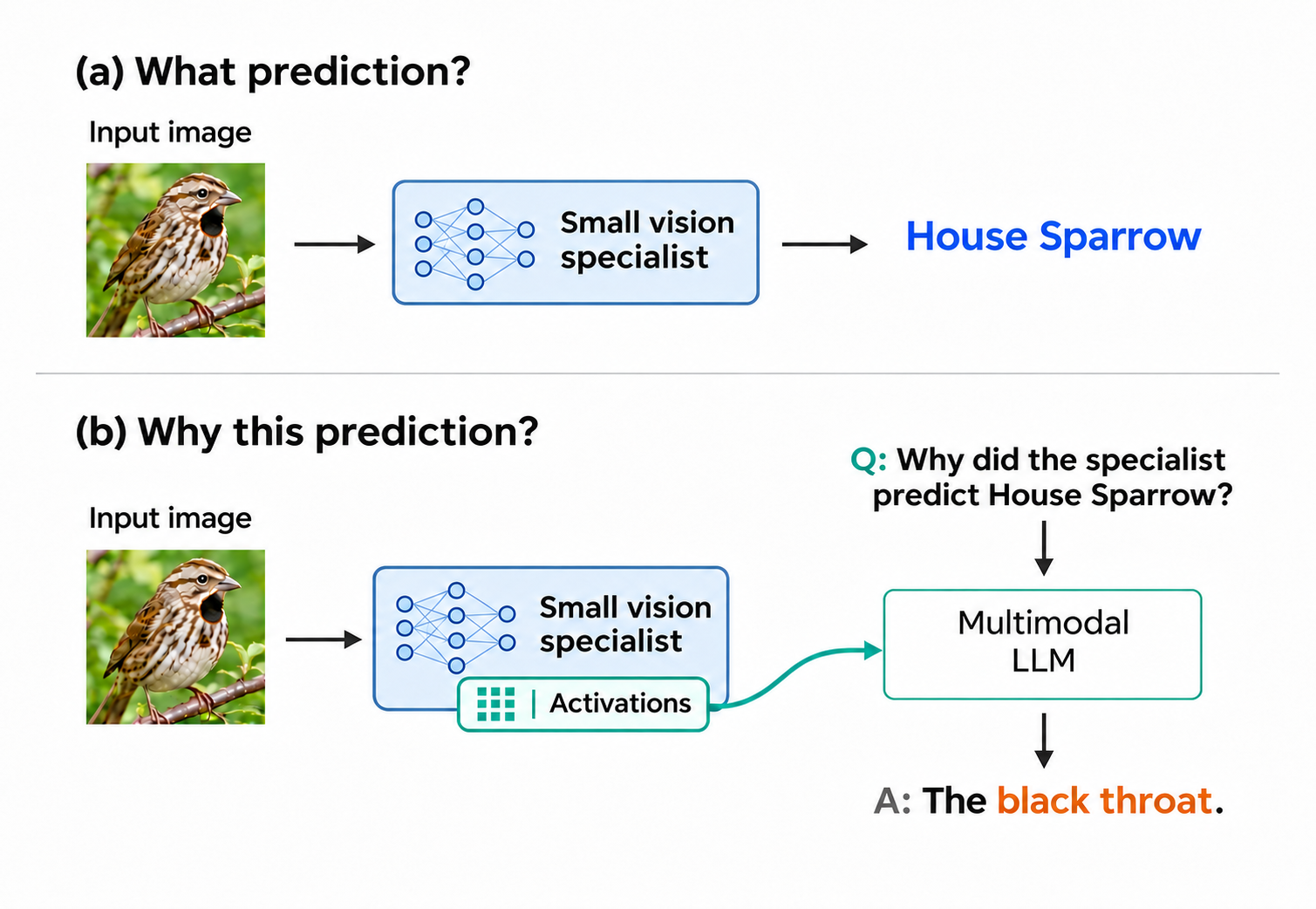}
  \caption{\textbf{From class prediction to querying a specialist.} (a) A small vision specialist outputs a class label. (b) The inset activation is mapped through our encoder to a multimodal LLM, which answers questions about the specialist's prediction.
  }
  \label{fig:teaser}
\end{figure}

We introduce \method{}, a lightweight bridge from specialist spatial activations to pseudo-visual tokens readable by a frozen VLM (Fig.~\ref{fig:teaser}). A reconstruction decoder recovers the specialist activation, discouraging collapse into a class-name code. Answer-token supervision grounds responses in measured specialist decisions and intervention features. Freezing both endpoints preserves the specialist's behavior and avoids VLM fine-tuning. \method{} only takes the specialist activations as input, without image pixels or tokens from the VLM's image encoder. Closest to our work, DeViL projects intermediate vision features into prefix tokens~\cite{dani2023devil}, while TEXTER retrieves prediction-specific concepts from a fixed bank~\cite{yamauchi2026texter}. Rather than relying on static image-caption pairs or concept banks, we introduce a new and effective data curation workflow for \method{}.

Faithful \acronym{} requires more than fluency: a plausible response may reflect the VLM's own prior rather than the supplied specialist state. To curate parallel activation--text supervision without human explanations, we construct controlled counterfactual pairs via localized visual interventions and record how the frozen specialist responds. Unlike prior editing pipelines that diagnose errors in order to retrain the classifier~\cite{chen2025diagnosis}, we keep the specialist fixed and retain both decision-changing edits and decision-preserving controls, since a visible edit need not alter model behavior. These interventions support both training and three pointwise evaluations, each querying a single state without access to any paired images or specialist predictions: \emph{Decision Readout} (recovering the specialist's prediction, including errors), \emph{Feature Diagnosis} (identifying the altered or relevant visual cue without hallucinating it on controls), and \emph{Hallucination Detection} (measuring stability across independent readouts of decision-preserving pairs).

We evaluate \method{} on iNaturalist~\cite{vanhorn2021benchmarking}, FunnyBirds~\cite{hesse2023funnybirds}, and NIH ChestX-ray14~\cite{wang2017chestxray}, pairing ViT~\cite{dosovitskiy2021vit} and ResNet-50~\cite{he2016resnet} specialists with frozen Qwen2.5-VL-3B~\cite{qwen2025vl} and Gemma-3-4B~\cite{gemma2025gemma3}. Across all twelve configurations, \method{} beats DeViL on decision readout (by up to +18 pp) and TEXTER on feature diagnosis (up to 12.6$\times$), while cutting fabrication by 33\% on average (leading in 10/12 settings). It also outperforms a capacity-matched adapter on Qwen's own encoder by 32 pp in iNaturalist decision readout, and enables off-the-shelf Qwen to beat medical VLMs on NIH feature diagnosis (87\% vs.\ at most 45\%) and transfer zero-shot to MIMIC-CXR at 94\% readout accuracy.

In summary, our contributions are threefold:
\begin{itemize}
  \item \textbf{Problem and interface:} We formulate \problem{} (\acronym{}) and introduce \method{}, a lightweight, reconstruction-regularized bridge translating frozen specialist activations into a frozen VLM without pixel inputs or endpoint tuning.
  \item \textbf{Counterfactual supervision and benchmark:} We design an intervention-driven curation pipeline and three pointwise probes testing decision faithfulness, feature diagnosis, and stability across changed and preserved controls.
  \item \textbf{Cross-domain and clinical validation:} Across natural, synthetic, and clinical benchmarks, \method{} surpasses translation, retrieval, and reader-encoder baselines, letting a general VLM outperform medical VLMs on NIH and transfer zero-shot to MIMIC-CXR.
\end{itemize}

\section{Related Work}
\label{sec:related_work}
Representation alignment is a fascinating research area, where several approaches draw inspiration from the Rosetta Stone~\cite{rosetta_neurons_iccv23,asif_neurips23,schnaus2026rosetta}. By providing a parallel Greek recension, the stone enabled deciphering ancient Egyptian scripts~\cite{parkinson1999cracking,buchwald2020riddle}. Extending this parallel-text view to cross-modal explanation, we position our contributions across four related research themes.

\paragraph{Explaining vision models in natural language.}
Early visual interpretability mapped individual units to fixed concept dictionaries~\cite{bau2017network,kim2018tcav} before advancing to open-vocabulary descriptions via exemplar regions, CLIP matching, or synthesized probes~\cite{hernandez2022milan,oikarinen2023clipdissect,bai2024dnd}, alongside interactive agents that experiment on classifiers~\cite{shaham2024maia}. To explain full predictions post hoc, recent methods either retrieve from a fixed concept bank by matching feature visualizations of prediction-critical neurons in CLIP space (TEXTER~\cite{yamauchi2026texter}) or project intermediate features into caption-decoder prefixes with dropout (DeViL~\cite{dani2023devil}, later applied to chest X-rays~\cite{rio2026understanding}). Orthogonal self-explaining vision--language models train jointly on human-written natural language explanations (NLEs)~\cite{park2018multimodal,wu2019faithful,marasovic2020natural,kayser2021evil,sammani2022nlxgpt}. Yet fixed banks cap expressivity, NLE pipelines require human rationales and alter the predictor, and caption-trained adapters lack question conditioning and counterfactual checks. \method{} requires no NLE corpus and learns a question-conditioned interface to one frozen specialist state, including its errors.

\paragraph{Verbalizing internal states of language models.}
Within LLM interpretability, decoding hidden states evolved from vocabulary projections~\cite{nostalgebraist2020logit,belrose2023tunedlens} to injecting activations back into a host LLM, first via zero-shot prompts~\cite{chen2024selfie,ghandeharioun2024patchscopes} and then through explainers trained on activation--question--answer supervision~\cite{pan2024latentqa,karvonen2025oracles}. Related decoders reconstruct states through a generated-text bottleneck~\cite{fraser2026nla} or map heterogeneous donor activations into a LoRA-tuned shared reader~\cite{zhao2026uav}. Because LLMs already operate in token space, these methods either leverage a shared linguistic substrate or adapt the reader. By contrast, \method{} translates a non-linguistic vision specialist while keeping both endpoints frozen, replacing a discrete text bottleneck with continuous activation reconstruction and intervention grounding.

\paragraph{Cross-model alignment and frozen interfaces.}
Representation alignment studies how independently trained models relate, uncovering shared functional units~\cite{rosetta_neurons_iccv23}, anchor-based relative spaces~\cite{moschella2023relative,asif_neurips23}, and unsupervised orthogonal maps between latent spaces~\cite{schnaus2026rosetta}. However, purely geometric matching recovers mainly coarse semantics and weakens with scale~\cite{koepke2026cave}, making unsupervised alignment alone insufficient for fine-grained specialist readout. Conversely, adapters like Flamingo and BLIP-2 link frozen visual encoders to language backbones for general perception~\cite{alayrac2022flamingo,li2023blip2}. \method{} adopts lightweight frozen-endpoint bridging and distributional alignment, but supplements them with reconstruction and intervention-derived QA supervision so one interface supports multiple specialist-grounded queries.

\paragraph{Counterfactual visual interventions.}
Causal evaluation in vision trades off controllability against realism: parametric 3D renderers offer exact part-level interventions~\cite{hesse2023funnybirds}, whereas real-image counterfactuals rely on generative editors, evolving from semantic latent steering~\cite{jacob2022steex} to instruction-guided diffusion~\cite{blackforestlabs2025kontext} and anatomy-preserving chest X-ray synthesis~\cite{min2025instructx2x,Kumar_2025_CVPR,pmlr-v301-kumar26a}. Prior pipelines typically judge the edited images themselves or surface attribute failures to rectify and retrain the classifier~\cite{chen2025diagnosis,Liu_2026_CVPR}. Rather than updating the specialist or scoring image synthesis, we keep the specialist frozen and turn measured decisions and edit descriptions into paired supervision across changed and preserved outcomes. This tests whether language readout tracks specialist behavior rather than visible edits, while allowing InstructX2X-trained clinical bridges~\cite{min2025instructx2x} to be evaluated on unedited, radiologist-annotated radiographs.

\section{Method}
\label{sec:method}

\begin{figure*}[t]
  \centering
  \includegraphics[width=\linewidth]{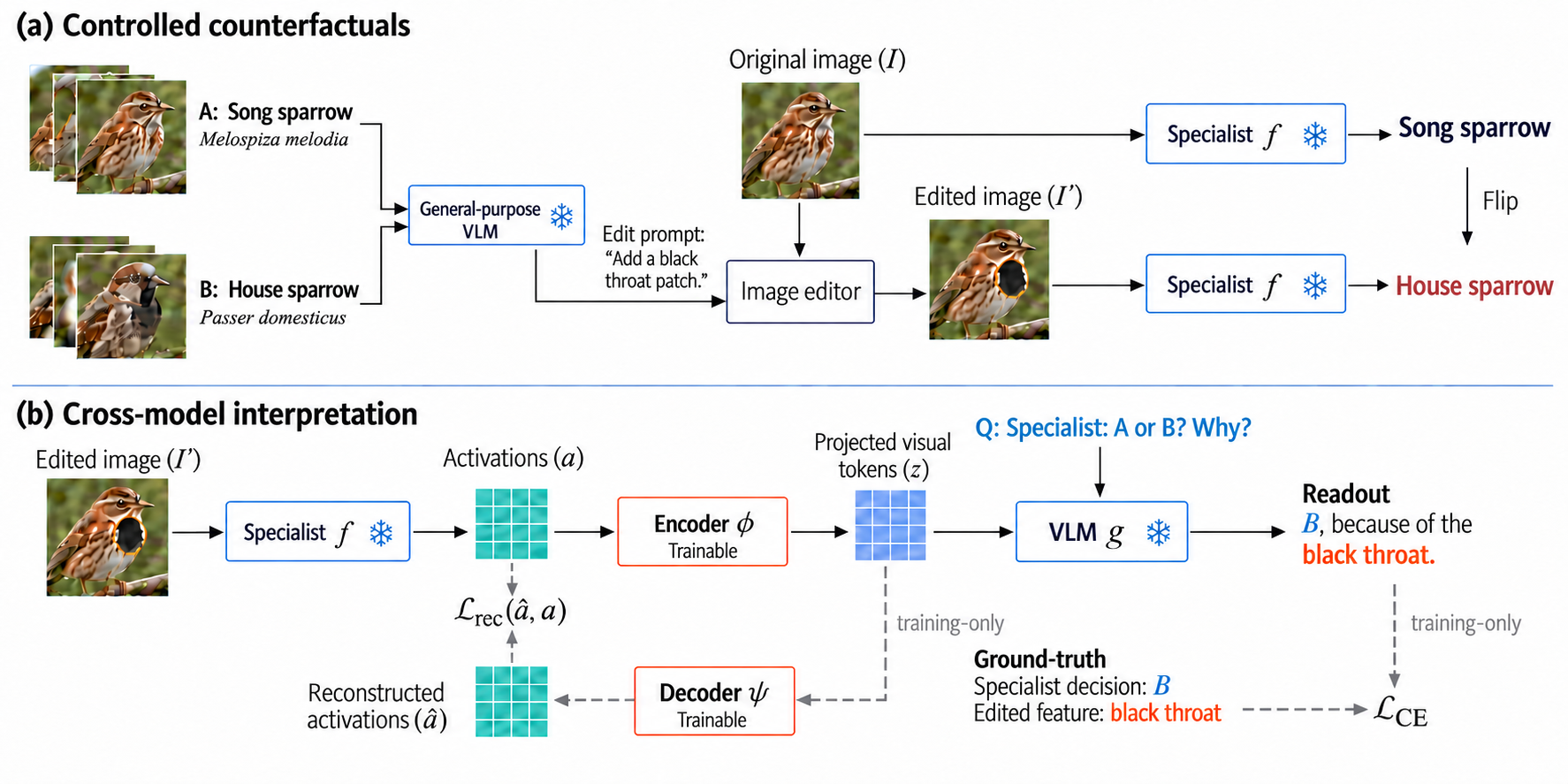}
  \caption{\textbf{\method{} learns natural language readout from visual interventions.} (a) A VLM proposes a localized edit $I\!\to\! I'$, and its description paired with frozen specialist predictions on $I$ and $I'$ sets the supervision targets. (b) During training, only $a_\ell(I')$ passes through $\phi$ into tokens $z_\ell(I')$ for the frozen VLM to answer question $q$ without image pixels or $a_\ell(I)$, while decoder $\psi$ reconstructs $a_\ell(I')$. Only $\phi$ and $\psi$ are updated ($\psi$ is dropped at inference), and pointwise evaluation reads $I$ and $I'$ in separate calls without sharing predictions; snowflakes mark frozen models and gray dashed paths indicate training-only components.}
  \label{fig:method}
\end{figure*}

Natural Language Readout (\acronym) asks a frozen VLM to express the decisions and related features of a frozen vision specialist.
\method{} employs a lightweight encoder that maps specialist activations into VLM visual tokens, while promoting information preservation using a reconstruction decoder.
We address the lack of annotated activation--text pairs through controlled visual interventions: by editing images and recording post-edit specialist predictions, we can pair each activation with the corresponding decision and visual feature description.
Figure~\ref{fig:method} summarizes training.

\subsection{Natural Language Readout}

Let $f$ be a frozen specialist classifier and $g$ a frozen VLM. Given an input image $J$, the specialist predicts the label $f(J)$ and produces spatial activations $a_\ell(J)$ at layer $\ell$. A transformer backbone directly produces $a_\ell(J)\in\mathbb{R}^{N\times d_{\textrm{a}}}$ as $N$ tokens, while convolutional feature maps are spatially resampled and flattened into patches. \acronym{} aims to answer questions $q$ regarding the specialist's decision or the visual features relevant to it. The decision to read out is $f(J)$, irrespective of its correctness.

\method{} employs a spatial encoder $\phi_{f \to g}$ as a bridge from specialist activations to VLM vision tokens, allowing both endpoints to remain frozen.  The encoder maps a specialist state to a sequence of projected visual tokens,
\begin{equation}
  z_\ell(J)=\phi_{f \to g}(a_\ell(J),\ell),
  \qquad z_\ell(J)\in\mathbb{R}^{N\times d_{\textrm{VLM}}},
  \label{eq:encoder}
\end{equation}
enabling direct pointwise readout, \textit{without pixel inputs}, via
\begin{equation}
  g\bigl(z_\ell(J),q\bigr).
  \label{eq:pointwise_readout}
\end{equation}

The encoder combines spatial embeddings with self-attention to preserve positional information, integrating context across the feature grid, before projecting into the VLM's token space. A layer embedding conditions translation on the source layer. Architectural and implementation details are in Section~\ref{sec:experiments} and the supplementary.

\subsection{Parallel Supervision from Visual Interventions}
\label{sec:faithfulness_data}

Starting with an image $I$, a localized visual modification, e.g., a targeted attribute edit, yields an edited image $I'$ paired with a description $F$ of altered visual features. Querying a frozen specialist $f$ on both images yields the original prediction $f(I)$ and post-intervention prediction $f(I')$. We label a pair as \emph{changed} when $f(I) \neq f(I')$ and \emph{preserved} otherwise, noting that visible interventions need not alter specialist decisions. Unlike diagnostic pipelines that synthesize counterfactuals to retrain or correct a classifier~\cite{chen2025diagnosis,Liu_2026_CVPR}, we keep $f$ frozen and treat interventions solely as offline supervision for the readout bridge $\phi_{f \to g}$.

\paragraph{From interventions to QA examples.}
We collect intervention results into pointwise activation--question--answer examples $(a_\ell(I'),q,y^\ast)$. When $q$ is a decision readout, $y^\ast = f(I')$, and when $q$ is a feature diagnosis question, $y^\ast = F$. Training never supplies $I$, $f(I)$, or $a_\ell(I)$.

\subsection{Learning Information-Preserving Translators}

The parallel examples make the specialist state accessible in language, while an activation autoencoder encourages preservation of specialist information beyond the training labels. We optimize the encoder $\phi_{f \to g}$ and a patchwise reconstruction decoder $\psi_{g \to f}$ jointly, with both endpoint models fixed. Note that $\psi_{g \to f}$ is removed after training.

Given the edited-state tokens, a question $q$, and a target answer $y^*$, cross-entropy is applied only to answer tokens:
\begin{equation}
  \mathcal{L}_{\mathrm{CE}}
  =-\sum_t\log p_g\!\left(y_t^*\mid z_\ell(I'),q,y_{<t}^*\right).
\end{equation}
Gradients pass through the frozen VLM into $\phi_{f \to g}$. The specialist's measured decisions anchor the readout, and the intervention descriptions supervise feature identification.

Decision supervision alone can compress the projected tokens into a brittle label code. To preserve the specialist's spatial state (using standardized activations), the decoder reconstructs the edited activation as $\hat a_\ell(I')=\psi_{g \to f}(z_\ell(I'))$:
\begin{equation}
  \mathcal{L}_{\mathrm{rec}}
  =\frac{1}{N}\sum_{p=1}^{N}
  \left[1-\cos\bigl(\hat a_{\ell,p}(I'),a_{\ell,p}(I')\bigr)\right].
\end{equation}
This cycle encourages $z_\ell(I')$ to retain specialist information, supporting decision accuracy and readout stability.

Additionally, sliced-Wasserstein matching~\cite{kolouri2019generalized} aligns projected specialist tokens $z_\ell(I')$ with the frozen VLM's native visual embeddings $e_g(I')\in\mathbb{R}^{M\times d_{\textrm{VLM}}}$ extracted from the same edited images. Sampling $K$ tokens from each stream over a minibatch gives matrices $Z,V\in\mathbb{R}^{K\times d_{\textrm{VLM}}}$. For random unit directions $\theta_r\sim\operatorname{Unif}(\mathbb{S}^{d_{\textrm{VLM}}-1})$, the empirical squared loss is
\begin{equation}
  \mathcal{L}_{\mathrm{SW}}
  =\frac{1}{RK}\sum_{r=1}^{R}
  \left\|\operatorname{sort}(Z\theta_r)
  -\operatorname{sort}(V\theta_r)\right\|_2^2,
  \label{eq:sw}
\end{equation}
where sorting makes the match distributional rather than positionwise and accommodates differing token counts ($N \neq M$). Keeping $z_\ell(I')$ on the VLM's native visual manifold aids fine-grained feature decoding and suppresses spurious flips. Since distributional matching alone only captures coarse semantics~\cite{schnaus2026rosetta,koepke2026cave}, we combine all three losses:
\begin{equation}
  \mathcal{L}
  =\mathcal{L}_{\mathrm{CE}}
  +\lambda_{\mathrm{rec}}\mathcal{L}_{\mathrm{rec}}
  +\lambda_{\mathrm{SW}}\mathcal{L}_{\mathrm{SW}}.
  \label{eq:training_objective}
\end{equation}

\section{Experiments}
\label{sec:experiments}

We evaluate Rosetta across natural, synthetic, and clinical domains using strictly disjoint source images for training and evaluation. Across twelve specialist--reader configurations, we benchmark decision readout, feature diagnosis, and hallucination detection, followed by clinical transfer and controlled ablations on iNaturalist.

\subsection{Datasets and Intervention Curation}

Each benchmark pairs frozen-specialist predictions with visual interventions or clinically annotated radiographs.

\noindent
{\bf iNaturalist (localized natural-image editing).}
Across 500 species~\cite{vanhorn2018inat,vanhorn2021benchmarking}, we select cross-genus confusion directions from the specialist's predictions and prompt a VLM to compare species reference groups, yielding a diagnostic attribute description $F$ without species names. FLUX.1 Kontext~\cite{blackforestlabs2025kontext} edits initially correct images, and generated pixels are composited inside a localized difference mask to tie the intervention to the modified region. We search edit strengths and seeds to retain both decision-changing and preserved pairs (acceptance criteria in the supplementary).

\noindent
{\bf FunnyBirds (renderer-grounded part removal).}
Across 50 synthetic classes composed of five parts (beak, wings, feet, eyes, tail)~\cite{hesse2023funnybirds}, we render single-part removals under fixed scene settings. The removed part defines $F$ and the specialist's response defines the changed or preserved outcome without generative editing.

\noindent
{\bf NIH ChestX-ray14 and MIMIC-CXR (X-ray).}
\revision{On NIH ChestX-ray14~\cite{wang2017chestxray}, InstructX2X~\cite{min2025instructx2x} generates 5,600 addition/removal pairs across seven findings from training images only. Specialist-specific filtering retains 2,684 pairs for ViT-S/16 and 2,013 for ResNet-50, including both target-decision flips and preserved decisions with an absolute target-probability change of at least 0.05. These edits are used only for training; Appendix~\ref{sec:appendix_nih_curation} details the targets and construction.}
Evaluation instead uses the unedited official test set (400 positive and 400 negative radiographs for DR, normal-patient references, and radiologist-annotated subsets for FD) alongside zero-shot transfer to MIMIC-CXR\revision{~\cite{johnson2019mimiccxr} (4,596-image test subset; Appendix~\ref{sec:appendix_mimic_eval})} with the NIH-trained specialist and bridge fixed.

\subsection{Experimental Setting}

We pair frozen specialists with frozen Qwen2.5-VL-3B~\cite{qwen2025vl} and Gemma-3-4B~\cite{gemma2025gemma3} readers and compare against Direct VLM, DeViL~\cite{dani2023devil}, and TEXTER~\cite{yamauchi2026texter} (where Qwen/Gemma denote DeViL's decoder and TEXTER's concept-bank generator; details in \revision{Appendix~\ref{sec:appendix_baseline_training}}).

\noindent
{\bf Models.}
Specialists are ViT-S/16 on iNaturalist and NIH, ViT-B/16 on FunnyBirds~\cite{dosovitskiy2021vit}, and ResNet-50~\cite{he2016resnet}. Rosetta reads 196 spatial tokens (dropping \textrm{CLS} for ViT, or interpolating ResNet-50 \texttt{layer4} to $14\times 14$). With both endpoints frozen, we train one bridge per specialist--reader pair: $\phi_{f\to g}$ maps tokens to width 1024, adds spatial and layer embeddings before three self-attention blocks, and projects to VLM token space, while $\psi_{g\to f}$ reconstructs standardized activations during training and is dropped at inference.

\noindent
{\bf Training.}
We train across all ViT blocks with layer conditioning and on \texttt{layer4} for ResNet-50, evaluating at the final layer (ViT block 11 or \texttt{layer4}). \revision{Optimization uses AdamW ($\beta_1=0.9$,$\beta_2=0.999$, weight decay 0.01), a constant $2\times10^{-4}$ learning rate without warm-up or decay, gradient-norm clipping at 1.0, and effective batch size 128 on NVIDIA RTX PRO 6000 Blackwell and H100 GPUs (15,000 steps on iNaturalist, 3,300 on FunnyBirds, and 7,600 on NIH). In Eq.~(\ref{eq:training_objective}), CE has unit weight with $\lambda_{\mathrm{rec}}=\lambda_{\mathrm{SW}}=0.3$; SW uses $R=256$ and $K=32$.}

\noindent
{\bf Baselines.}
\emph{Direct VLM} reads one image per call through the reader's native vision encoder, without specialist activations.
Our DeViL adaptation uses captions generated from specialist features and prefixed by its decision during training. TEXTER retrieves class-conditioned concepts and is evaluated directly from its concept images and ranked lists.

\definecolor{rosettabg}{HTML}{EEF4FF}
\definecolor{refgray}{HTML}{7A828E}

\begin{table*}[!t]
  \centering
  \footnotesize
  \caption{\textbf{Pointwise specialist readout across twelve settings.} Decision readout (DR), feature diagnosis (FD), and fabrication rate (Fab.) are percentages (Sec.~\ref{sec:benchmarks}, Appendix~\ref{sec:appendix_benchmarks}); bold and underlined denote best and second-best among specialist readout interfaces per block. \textcolor{refgray}{Direct VLM} reads raw images without specialist access and is shown as an unranked pixel-only reference. Qwen2.5-VL-3B and Gemma-3-4B serve as reader (Direct VLM, Rosetta), decoder (DeViL~\cite{dani2023devil}), or concept-bank generator (TEXTER~\cite{yamauchi2026texter}, class-conditioned on DR).}
  \label{tab:main_results}
  \renewcommand{\arraystretch}{0.95}
  \setlength{\tabcolsep}{11.5pt}
  \begin{tabular*}{\textwidth}{@{\extracolsep{\fill}}ll@{\extracolsep{0pt}\hspace{2\tabcolsep}}l rrr rrr@{}}
    \toprule
    & & & \multicolumn{3}{c}{Qwen2.5-VL-3B} & \multicolumn{3}{c@{}}{Gemma-3-4B} \\
    \cmidrule(lr){4-6}\cmidrule(l){7-9}
    Dataset & Specialist & Interface & DR$\uparrow$ & FD$\uparrow$ & Fab.$\downarrow$ & DR$\uparrow$ & FD$\uparrow$ & Fab.$\downarrow$ \\
    \midrule
    iNaturalist~\cite{vanhorn2018inat,vanhorn2021benchmarking}      & ViT-S/16  & \textcolor{refgray}{Direct VLM (pixels)} & \textcolor{refgray}{5.0} & \textcolor{refgray}{31.3} & \textcolor{refgray}{36.8} & \textcolor{refgray}{4.0} & \textcolor{refgray}{38.8} & \textcolor{refgray}{37.4} \\
                     &           & TEXTER         & \textbf{74.0}    & 4.5              & 25.5             & \textbf{74.0}    & 3.0              & \underline{25.5} \\
                     &           & DeViL          & 58.0             & \underline{16.7} & \underline{22.5} & 51.0             & \underline{18.2} & 31.4             \\
                     &           & \cellcolor{rosettabg}\textbf{Rosetta (ours)} & \cellcolor{rosettabg}\underline{71.0} & \cellcolor{rosettabg}\textbf{42.4} & \cellcolor{rosettabg}\textbf{13.8} & \cellcolor{rosettabg}\underline{66.0} & \cellcolor{rosettabg}\textbf{37.9} & \cellcolor{rosettabg}\textbf{19.0} \\
    \cmidrule{2-9}
                     & ResNet-50 & \textcolor{refgray}{Direct VLM (pixels)} & \textcolor{refgray}{10.0} & \textcolor{refgray}{29.7} & \textcolor{refgray}{37.1} & \textcolor{refgray}{5.0} & \textcolor{refgray}{31.7} & \textcolor{refgray}{25.5} \\
                     &           & TEXTER         & \underline{68.0} & 6.9              & 29.4             & \underline{68.0} & 6.2              & 29.4             \\
                     &           & DeViL          & \underline{68.0} & \underline{23.4} & \underline{19.2} & 66.0             & \textbf{30.3}    & \underline{20.6} \\
                     &           & \cellcolor{rosettabg}\textbf{Rosetta (ours)} & \cellcolor{rosettabg}\textbf{72.0} & \cellcolor{rosettabg}\textbf{35.2} & \cellcolor{rosettabg}\textbf{15.1} & \cellcolor{rosettabg}\textbf{71.0} & \cellcolor{rosettabg}\underline{28.3} & \cellcolor{rosettabg}\textbf{16.1} \\
    \midrule
    FunnyBirds~\cite{hesse2023funnybirds}       & ViT-B/16  & \textcolor{refgray}{Direct VLM (pixels)} & \textcolor{refgray}{9.0} & \textcolor{refgray}{18.6} & \textcolor{refgray}{12.0} & \textcolor{refgray}{3.0} & \textcolor{refgray}{5.7} & \textcolor{refgray}{4.7} \\
                     &           & TEXTER         & \textbf{67.0}    & 7.4              & \underline{23.7} & \textbf{67.0}    & 5.5              & 23.7             \\
                     &           & DeViL          & 54.0             & \underline{54.6} & 24.5             & 53.0             & \underline{53.8} & \underline{23.0} \\
                     &           & \cellcolor{rosettabg}\textbf{Rosetta (ours)} & \cellcolor{rosettabg}\underline{65.0} & \cellcolor{rosettabg}\textbf{66.9} & \cellcolor{rosettabg}\textbf{12.3} & \cellcolor{rosettabg}\underline{65.0} & \cellcolor{rosettabg}\textbf{62.0} & \cellcolor{rosettabg}\textbf{13.2} \\
    \cmidrule{2-9}
                     & ResNet-50 & \textcolor{refgray}{Direct VLM (pixels)} & \textcolor{refgray}{5.0} & \textcolor{refgray}{18.0} & \textcolor{refgray}{14.0} & \textcolor{refgray}{3.0} & \textcolor{refgray}{7.0} & \textcolor{refgray}{6.0} \\
                     &           & TEXTER         & 50.0             & 6.1              & 39.7             & 50.0             & 5.4              & 39.7             \\
                     &           & DeViL          & \underline{52.0} & \underline{36.1} & \underline{27.0} & \underline{53.0} & \underline{39.3} & \underline{27.2} \\
                     &           & \cellcolor{rosettabg}\textbf{Rosetta (ours)} & \cellcolor{rosettabg}\textbf{70.0} & \cellcolor{rosettabg}\textbf{63.9} & \cellcolor{rosettabg}\textbf{12.2} & \cellcolor{rosettabg}\textbf{70.0} & \cellcolor{rosettabg}\textbf{60.9} & \cellcolor{rosettabg}\textbf{12.5} \\
    \midrule
    NIH ChestX-ray14~\cite{wang2017chestxray} & ViT-S/16  & \textcolor{refgray}{Direct VLM (pixels)} & \textcolor{refgray}{7.0} & \textcolor{refgray}{12.0} & \textcolor{refgray}{16.0} & \textcolor{refgray}{17.0} & \textcolor{refgray}{11.8} & \textcolor{refgray}{9.8} \\
                     &           & TEXTER         & 50.0             & 40.8             & 51.0             & 50.0             & 35.6             & 51.0             \\
                     &           & DeViL          & \underline{89.0} & \underline{73.5} & \underline{12.5} & \underline{87.0} & \underline{71.7} & \underline{11.0} \\
                     &           & \cellcolor{rosettabg}\textbf{Rosetta (ours)} & \cellcolor{rosettabg}\textbf{91.0} & \cellcolor{rosettabg}\textbf{87.0} & \cellcolor{rosettabg}\textbf{10.8} & \cellcolor{rosettabg}\textbf{90.0} & \cellcolor{rosettabg}\textbf{75.9} & \cellcolor{rosettabg}\textbf{10.0} \\
    \cmidrule{2-9}
                     & ResNet-50 & \textcolor{refgray}{Direct VLM (pixels)} & \textcolor{refgray}{10.0} & \textcolor{refgray}{10.4} & \textcolor{refgray}{13.2} & \textcolor{refgray}{24.0} & \textcolor{refgray}{13.3} & \textcolor{refgray}{12.8} \\
                     &           & TEXTER         & 50.0             & 54.5             & \textbf{0.0}     & 50.0             & 49.9             & \textbf{0.0}     \\
                     &           & DeViL          & \underline{87.0} & \underline{71.9} & 16.8             & \underline{89.0} & \textbf{68.1}    & \underline{7.8}  \\
                     &           & \cellcolor{rosettabg}\textbf{Rosetta (ours)} & \cellcolor{rosettabg}\textbf{92.0} & \cellcolor{rosettabg}\textbf{82.3} & \cellcolor{rosettabg}\underline{6.8} & \cellcolor{rosettabg}\textbf{90.0} & \cellcolor{rosettabg}\underline{67.0} & \cellcolor{rosettabg}12.5 \\
    \bottomrule
  \end{tabular*}
\end{table*}

\subsection{Evaluating Natural Language Readout}
\label{sec:benchmarks}

We evaluate decision readout (DR), feature diagnosis (FD), and hallucination detection. FD measures identification of the target feature under dataset-specific scoring rules. Hallucination detection reports the fabrication rate on specialist decision-preserving pairs. Rosetta and DeViL generate open-ended text, while TEXTER supplies concept images or ranked concepts. Decision names are parsed from text, and feature matches use task-specific rules, including a Qwen3-VL-8B-Instruct judge where needed. \revision{Appendix~\ref{sec:appendix_benchmarks}} specifies the prompts, denominators, and scoring rules.

\noindent
{\bf Decision readout.}
For a single query image, the readout names the specialist's decision. We parse its first class name and compare it with the specialist's measured prediction. Accuracy is averaged across changed and preserved pairs, or positive and negative NIH cases.

\noindent
{\bf Feature diagnosis.}
We ask whether the readout identifies the relevant visual cue rather than repeating a class-typical trait. For iNaturalist and FunnyBirds, target and control images are queried independently; FD requires the edited attribute or removed part to be named only on the target. This is a joint event, not the difference of aggregate hit rates. NIH evaluates identification of radiologist-annotated findings that the specialist reads as positive.

\noindent
{\bf Hallucination detection.}
On pairs where the specialist's decision is unchanged, we independently read the two states. A differing pair of decoded decisions is a fabricated change. We report the fabrication rate, where lower is better; this measures stability, not whether either decoded decision is correct.

\subsection{Main Results}
\begin{figure*}[tp]
\vspace{-3mm}
  \centering
  \includegraphics[width=\textwidth]{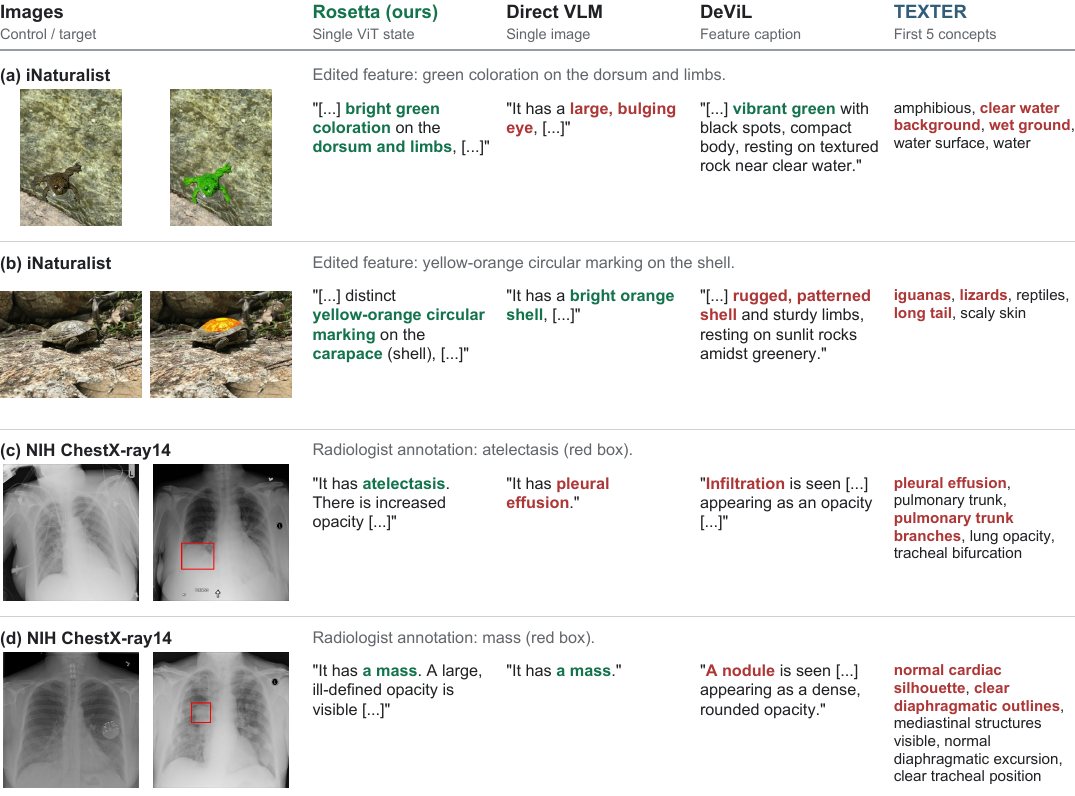}
  \caption{\textbf{Pointwise feature diagnosis.} Representative original/edited iNaturalist pairs (a,b) and normal-reference/unedited NIH test radiographs (c,d), showing verbatim right-hand responses. Gray text gives the target cue, red boxes mark ground-truth regions, green highlights target matches, and red marks off-target text. Rosetta and Direct VLM use Qwen2.5-VL-3B.}
  \label{fig:benchmark_dashboard}
\end{figure*}

We apply these pointwise probes across twelve specialist--reader configurations as summarized in Table~\ref{tab:main_results} and Figure~\ref{fig:benchmark_dashboard}. Overall, Rosetta strikes the strongest balance, whereas pixel-only prompting and explanation baselines either drift from specialist decisions or miss visual cues.

\noindent
{\bf Decision readout and stability.}
Across every setting, Rosetta outperforms Direct VLM (65\%--92\% DR vs.\ 3\%--24\%) and outperforms DeViL in all twelve DR comparisons, with gains up to +15 percentage points (pp) on iNaturalist (ViT-S/16, Gemma) and +18 pp on FunnyBirds (ResNet-50, Qwen). While TEXTER edges Rosetta on iNaturalist and FunnyBirds ViT DR (74\% and 67\%), its retrieval is conditioned on the specialist's supplied prediction rather than class-blind readout; on NIH ChestX-ray14, TEXTER drops to 50\% DR with 51\% (ViT-S/16) and 0\% (ResNet-50) fabrication, reflecting threshold-crossing failures when feeding color feature-visualization images (MACO) to grayscale-trained classifiers. On decision-preserving pairs, Rosetta achieves the lowest fabrication rate against both baselines in 10 of 12 settings (6.8\%--19\%, cutting fabrication by 33\% on average over the stronger baseline) and beats DeViL in 11 of 12 settings. A low fabrication rate alone does not imply a correct decision readout: a method can consistently return the same wrong class on both images (e.g., Direct VLM on FunnyBirds Gemma, or TEXTER on NIH ResNet-50 with 50\% DR and 0\% Fab.).

\noindent
{\bf Feature diagnosis.}
Rosetta outperforms TEXTER across all twelve configurations and outperforms DeViL in all but the two Gemma-3-4B ResNet-50 runs. The largest gains appear on localized interventions in iNaturalist and FunnyBirds: because TEXTER matches sparse neuron visualizations against a fixed concept bank rather than answering feature queries from the spatial state, it rarely isolates edited attributes ($<8\%$ FD vs.\ 28\%--67\% for Rosetta). With Qwen2.5-VL-3B, Rosetta leads every domain and backbone, confirming that specialist activations retain fine-grained visual evidence without pixel inputs. With Gemma-3-4B, Rosetta still leads on FunnyBirds and NIH ViT-S/16, trailing slightly only against raw-pixel Direct VLM on iNaturalist or multi-stage DeViL on ResNet-50. Even when Direct VLM describes visible differences from pixels, it fails at decision readout ($\le 10\%$ DR on iNaturalist), underscoring that recovering subtle attributes from a single final layer (especially ResNet-50's coarser \texttt{layer4} representation) is more demanding for a frozen Gemma reader than viewing images directly or pooling earlier stages.

\noindent
{\bf Qualitative comparison.}
Figure~\ref{fig:benchmark_dashboard} illustrates pointwise feature diagnosis on selected iNaturalist edits and unedited NIH radiographs. In the natural-image cases (a,b), Rosetta identifies the edited dorsum coloration and carapace marking without naming them on the unedited controls, whereas Direct VLM focuses on off-target traits, DeViL produces generic scene captions, and TEXTER retrieves broad habitat or taxonomic concepts (e.g., water surface, reptiles). On the clinical radiographs (c,d), Rosetta correctly names atelectasis and mass, while baseline responses frequently confuse related findings (pleural effusion, infiltration, nodule) or default to normal-anatomy concepts.

\subsection{Analysis}
\begin{table*}[!t]
  \centering
  \footnotesize
  \caption{\textbf{Medical VLM comparison and zero-shot cross-dataset transfer.} Evaluates an NIH ChestX-ray14-trained ViT-S/16 specialist and fixed Rosetta bridges zero-shot on MIMIC-CXR against direct medical VLMs ($^\dagger$pretrained on chest X-ray corpora overlapping MIMIC-CXR/NIH). DR and Fab.\ follow Table~\ref{tab:main_results}, and FD is the target-finding hit rate; bold and underlined denote best and second-best per column.}
  \vspace{-2mm}
  \label{tab:medical_transfer}
  \renewcommand{\arraystretch}{0.98}
  \setlength{\tabcolsep}{4pt}
  \begin{tabular*}{\textwidth}{@{\extracolsep{\fill}}ll@{\extracolsep{0pt}\hspace{2\tabcolsep}}l rrr rrr}
    \toprule
    & & & \multicolumn{3}{c}{NIH ChestX-ray14 \emph{(In-Domain)}} & \multicolumn{3}{c}{MIMIC-CXR \emph{(Zero-Shot Transfer)}} \\
    \cmidrule(lr){4-6}\cmidrule(lr){7-9}
    Paradigm & Input & Model / Reader & DR$\uparrow$ & FD$\uparrow$ & Fab.$\downarrow$ & DR$\uparrow$ & FD$\uparrow$ & Fab.$\downarrow$ \\
    \midrule
    Direct Medical VLM & \textcolor{refgray}{Raw radiographs} & MedGemma-4B$^\dagger$    & 48.0 & 45.0 & 53.5 & 53.0 & \textbf{86.8} & 37.2 \\
                       & \textcolor{refgray}{(no specialist)} & MedGemma-27B$^\dagger$   & 36.0 & 42.0 & 64.5 & 41.0 & 56.2          & 52.8 \\
                       &                                      & CheXagent-2-3B$^\dagger$ & 52.0 & 18.4 & 17.5 & 50.0 & 33.8          & 20.5 \\
    \midrule
    \textbf{Rosetta (ours)} & NIH ViT-S/16        & \cellcolor{rosettabg}\textbf{Qwen2.5-VL-3B}            & \cellcolor{rosettabg}\textbf{91.0}               & \cellcolor{rosettabg}\textbf{87.0}               & \cellcolor{rosettabg}10.8                        & \cellcolor{rosettabg}\textbf{94.0}            & \cellcolor{rosettabg}74.0                        & \cellcolor{rosettabg}\textbf{4.8}     \\
                            & spatial activations & \cellcolor{rosettabg}\textbf{Gemma-3-4B}               & \cellcolor{rosettabg}\underline{90.0}            & \cellcolor{rosettabg}75.9                        & \cellcolor{rosettabg}\underline{10.0}            & \cellcolor{rosettabg}\underline{92.0}         & \cellcolor{rosettabg}74.8                        & \cellcolor{rosettabg}\underline{7.5}  \\
                            & \textcolor{refgray}{(no pixels)} & \cellcolor{rosettabg}\revision{\textbf{MedGemma-4B$^\dagger$}} & \cellcolor{rosettabg}\revision{\underline{90.0}} & \cellcolor{rosettabg}\revision{\underline{83.5}} & \cellcolor{rosettabg}\revision{\textbf{9.0}} & \cellcolor{rosettabg}\revision{90.0}          & \cellcolor{rosettabg}\revision{\underline{75.0}} & \cellcolor{rosettabg}\revision{10.2} \\
    \bottomrule
  \end{tabular*}
\end{table*}

\begin{table}[!t]
  \centering
  \footnotesize
  \caption{\textbf{Ablation and control analyses on iNaturalist.} All specialist-readout rows use frozen ViT-S/16 and Qwen2.5-VL-3B; DR, FD, and Fab.\ follow Table~\ref{tab:main_results}. \textcolor{refgray}{(a)} adapts Qwen's native image encoder on pixels without the specialist; bold and underlined denote best and second-best among specialist-activation variants.}
  \label{tab:analysis_ablations}
  \renewcommand{\arraystretch}{0.98}
  \setlength{\tabcolsep}{6.5pt}
  \begin{tabularx}{\linewidth}{X rrr}
    \toprule
    Variant & DR$\uparrow$ & FD$\uparrow$ & Fab.$\downarrow$ \\
    \midrule
    \rowcolor{rosettabg}\textbf{Rosetta (full, ours)} & \textbf{71.0} & \textbf{42.4} & \textbf{13.8} \\
    \midrule
    \multicolumn{4}{l}{\textcolor{slateheader}{\emph{(a) Feature source (pixel control, no specialist)}}} \\
    \textcolor{refgray}{Qwen encoder + adapter + our data} & \textcolor{refgray}{39.0} & \textcolor{refgray}{43.9} & \textcolor{refgray}{39.3} \\
    \midrule
    \multicolumn{4}{l}{\textcolor{slateheader}{\emph{(b) Supervision and translator architecture}}} \\
    DeViL + captions & 58.0 & 16.7 & 22.5 \\
    DeViL + our data & 65.0 & 31.8 & 17.8 \\
    \midrule
    \multicolumn{4}{l}{\textcolor{slateheader}{\emph{(c) Objective design}}} \\
    w/o reconstruction loss ($\mathcal{L}_{\mathrm{rec}}$) & \underline{69.0} & \textbf{42.4} & \underline{16.1} \\
    w/o sliced-Wasserstein loss ($\mathcal{L}_{\mathrm{SW}}$) & \underline{69.0} & \underline{34.8} & 18.5 \\
    \bottomrule
  \end{tabularx}
\end{table}

We evaluate clinical cross-dataset transfer (Table~\ref{tab:medical_transfer}) and isolate feature-source, supervision, and objective contributions on iNaturalist across 500 fine-grained natural classes with paired counterfactual test edits (Table~\ref{tab:analysis_ablations}).

\noindent
{\bf Medical VLMs and cross-dataset transfer.}
Table~\ref{tab:medical_transfer} tests whether medical pretraining alone yields faithful specialist readout and whether an NIH-trained bridge transfers zero-shot to MIMIC-CXR. Even domain-specialized medical VLMs perform near chance on decision readout (36\%--53\% DR) with high fabrication (up to 64.5\%), reporting their own image-based clinical impression rather than the classifier's decision, a gap that scaling MedGemma from 4B to 27B fails to close. By contrast, keeping both the NIH-trained specialist and bridge fixed, all three Rosetta readers sustain 90\%--94\% DR and low fabrication (4.8\%--10.8\%) across both cohorts, confirming that the bridge tracks the specialist's decision boundary across datasets rather than NIH-specific artifacts. Remarkably, bridging a compact NIH specialist enables off-the-shelf Qwen2.5-VL-3B to surpass all medical VLMs on NIH (87\% FD vs.\ at most 45\%) and lead MIMIC-CXR DR (94\%) and stability (4.8\% Fab.), despite MedGemma's MIMIC-CXR training and CheXagent-2-3B's NIH and MIMIC-CXR training exposure. While direct MedGemma-4B attains higher raw finding recall on in-domain MIMIC-CXR (86.8\% vs.\ 74\%--75\% for Rosetta), pairing that same MedGemma-4B with our bridge lifts its DR to 90\% and cuts fabrication to $\le 10.2\%$ on both datasets. Together, these cross-dataset gains show how frozen domain specialists can turn general-purpose VLMs into reliable clinical interfaces without medical pretraining of the reader, even as surfacing genuinely unnamed biomarkers beyond language-guided edits~\cite{chen2025diagnosis} remains open. Appendices~\ref{sec:appendix_mimic_eval} and~\ref{sec:appendix_medical_baselines} detail the splits, specialist performance, medical-VLM settings, and potential pretraining overlap.

\noindent
{\bf Why read specialist activations?}
\label{sec:activation_analysis}
Table~\ref{tab:analysis_ablations}(a) isolates the contribution of specialist features by comparing Rosetta (27.91M trainable parameters) against a capacity-matched adapter (29.66M parameters) applied to Qwen's frozen image encoder. Specifically, the control reads Qwen's final post-merger visual tokens (after the last vision block and $2\times 2$ PatchMerger MLP projection) from the edited image using the same counterfactual QA data, generation budget, and training objectives, with source-specific projections and reconstruction heads matching dimensions. Although adapting Qwen's own encoder slightly raises FD over Rosetta by leveraging visual features directly, it trails Rosetta by 32 pp in DR (39\% vs.\ 71\%) and nearly triples fabrication on decision-preserving edits (39.3\% vs.\ 13.8\%). Thus, specialist activations convey decision signature and edit invariance that cannot be recovered by supervising Qwen's visual features alone. Combined with recovering sub-decision cues absent from class labels (such as specific missing parts on FunnyBirds and multi-finding targets on MIMIC-CXR), this shows Rosetta reads specialist representations rather than imitating output logits from images.

\noindent
{\bf Contributions of data and method.}
Table~\ref{tab:analysis_ablations}(b) separates the benefit of counterfactual supervision from the additional benefit of Rosetta on iNaturalist with ViT-S/16 and Qwen. Replacing DeViL's caption supervision with our counterfactual data improves DR from 58\% to 65\% and FD from 16.7\% to 31.8\%, while reducing fabrication from 22.5\% to 17.8\%. Using our data, Rosetta further improves DR by 6 pp and FD by 10.6 pp, with a 4-pp reduction in fabrication. Thus, the gains are not attributable to the data alone: Rosetta's translation and training formulation provides additional benefits over adapting DeViL to our data. This comparison assesses the method as a whole, rather than isolating individual architectural or loss terms.

\noindent
{\bf Design choices.}
Table~\ref{tab:analysis_ablations}(c) evaluates the reconstruction and sliced-Wasserstein (SW) objectives on iNaturalist with ViT-S/16 and Qwen. Removing $\mathcal{L}_{\mathrm{rec}}$ reduces DR by 2 pp and raises fabrication by 2.3 pp while leaving FD unchanged, reflecting label-code collapse that weakens decision readout and stability. Removing $\mathcal{L}_{\mathrm{SW}}$ incurs the same 2 pp DR drop, yet lowers FD by 7.6 pp and more than doubles the fabrication penalty (+4.7 pp vs.\ +2.3 pp). Together with $\mathcal{L}_{\mathrm{CE}}$ in Eq.~(\ref{eq:training_objective}), both training-only regularizers play complementary roles: patchwise $\mathcal{L}_{\mathrm{rec}}$ preserves the specialist's spatial state, whereas distributional $\mathcal{L}_{\mathrm{SW}}$ keeps translated tokens on the VLM's visual manifold for fine-grained attribute decoding.

\noindent
{\bf Limitations.}
Our evaluations verify readout faithfulness under controlled input interventions (DR, FD, and fabrication), which does not by itself establish causal necessity inside the specialist $f$ via direct latent interventions. Combining \method{} with concept-sensitivity or activation-patching probes~\cite{kim2018tcav,ghandeharioun2024patchscopes} to suppress or perturb interpreted features inside $f$ would directly test whether decoded attributes drive the specialist's forward computation.

\section{Conclusion}
\label{sec:conclusion}

We introduced \method, an information-preserving adapter that maps one frozen specialist state into a frozen VLM's visual-token space for decision readout, feature diagnosis, and hallucination detection. Across twelve specialist--reader configurations spanning natural, synthetic, and clinical benchmarks, \method{} consistently improves faithfulness over feature-translation and concept-retrieval baselines, and outperforms a capacity-matched adapter on the reader's own vision encoder by 32 pp in decision readout.

Notably, bridging an NIH-trained specialist enables off-the-shelf Qwen2.5-VL-3B to outperform domain-pretrained medical VLMs (including MedGemma-27B and CheXagent-2-3B) on NIH feature diagnosis (87\% vs.\ at most 45\%) and transfer zero-shot to MIMIC-CXR at 94\% decision readout and 4.8\% fabrication without medical reader pretraining. Together, these results offer a glimpse of how cross-model translation can make domain experts conversable, empowering agentic workflows and accelerating scientific discovery.

\section*{LLM Usage Statement}
LLMs assisted with manuscript refinement, related work organization, code and figure formatting, and data annotation. The experimental protocol also uses VLMs to propose edit instructions and candidate concepts, and an LLM judge to evaluate generated responses, as described in the paper. Research ideas, experimental protocols, implementations, analyses, and scientific claims were designed and verified by the authors.

{
    \small
    \bibliographystyle{ieeenat_fullname}
    \bibliography{main}
}

\clearpage
\appendix
\section{Evaluation Protocol}
\label{sec:appendix_benchmarks}

We evaluate whether language readout reflects a specialist's decision, identifies relevant visual evidence, and remains stable when the decision does not change. These correspond to decision readout (DR), feature diagnosis (FD), and fabrication rate (Fab.) in Table~\ref{tab:main_results}. DR and FD are better when higher; Fab. is better when lower. Each image is read independently; pairs used for evaluation are never jointly presented to pointwise Rosetta.

\subsection{Evaluation Sets and Method Inputs}
\label{sec:appendix_eval_inputs}
Each decision-evaluation example contains two states $(I,I')$: an original photograph and its FLUX edit on iNaturalist, a complete bird and a part-removed render on FunnyBirds, or a normal reference and a test radiograph on NIH. The second state is the query for DR. The two state-wise outputs are generated independently; neither call receives the other output or the specialist's prediction in its question. On specialist-preserving pairs, their disagreement determines fabrication. For DR, the first two datasets are partitioned by whether the specialist's decision changes; NIH is partitioned by whether the specialist reads the test image as positive or negative.

\paragraph{Specialist targets and NIH references.}
For iNaturalist and FunnyBirds, the reference decision is the specialist's top-1 class among 500 species or 50 rendered classes. NIH uses 14 finding probabilities $p_c(J)$ and their class-specific thresholds $\tau_c$. The primary reading is the finding maximizing $p_c(J)/\tau_c$, or ``no finding'' if all probabilities are below threshold. A normal reference is sampled at random from the test set, from a different patient, subject to $p_c(I)<0.7\tau_c$ for every finding. For fabrication-rate evaluation, both the reference and the test image must be specialist-negative. Reference images are not used for NIH FD.

\paragraph{Rosetta and Direct VLM.}
Rosetta receives only specialist activations, not logits or \textrm{CLS} tokens: the 196 patch tokens from ViT block 11 (zero-indexed), or the ResNet-50 \texttt{layer4} feature map interpolated to $14\times14$. The bridge maps these features to reader tokens, without image pixels. Direct VLM receives one image through its native vision encoder and no specialist features. Qwen and Gemma are the language readers. Decision questions are answered freely, without the forced ``It has'' prefix used for feature diagnosis. The class vocabulary supplied to Direct VLM constrains the response format but does not reveal the specialist's image-specific decision.

\paragraph{DeViL.}
A translation transformer converts features from the specialist's layers into ten prefix tokens for the frozen Qwen or Gemma decoder. The same caption is reused for all evaluations: the method is not separately queried about the decision or feature. At inference, feature dropout is disabled and the decoder greedily generates at most 50 tokens using ``Write a caption for this image.''; neither pixels nor a target label are supplied.

\paragraph{TEXTER.}
TEXTER does not generate a textual decision. Integrated Gradients of the specialist's predicted-class logit selects six SAE units for MACO visualization; the resulting concept image is used to rank the concept bank. Following the concept-image validity test in TEXTER~\cite{yamauchi2026texter}, we classify each of the six crops used during retrieval with the specialist and average their logits. The resulting decision is top-1 for iNaturalist and FunnyBirds, or the threshold-based primary reading for NIH. On specialist-preserving pairs, disagreement between the two independently classified concept images counts as fabrication; the top-ten ranked concepts are used for FD. Qwen/Gemma identify the concept-bank generator, not a downstream reader; decision-readout and fabrication scores are independent of the textual bank. Since the concept image is conditioned on a supplied specialist class, its DR measures class-conditioned consistency rather than class-blind readout. Non-finite MACO outputs count as failures. NIH concept images are in color whereas its specialist was trained on grayscale radiographs, which can affect threshold crossings.

\subsection{Decision Readout}
\label{sec:appendix_dr}
Decision readout tests whether the output recovers the specialist's own prediction, including its errors. For the second state $I'$, we compare the decoded decision $d(I')$ with the specialist's measured decision $f(I')$. An unparseable response is incorrect. We average the two subgroup accuracies rather than pooling examples; subscripts 1 and 0 denote changed and preserved decisions for iNaturalist and FunnyBirds, or positive and negative readings for NIH:
\begin{equation}
  \mathrm{DR}=\tfrac12\bigl(\mathrm{Acc}_{1}+\mathrm{Acc}_{0}\bigr).
\end{equation}
This prevents the more common preserved cases from dominating the score. Confidence words and reported probabilities do not enter the decision score.

\paragraph{Text parsing.}
Rosetta, Direct VLM, and DeViL share deterministic parsing rules; no LLM judge is used. On iNaturalist, we search the response for the 500 species names and take the earliest occurrence, preferring the longer name when names overlap. A missing name is unparseable. On FunnyBirds, we take the first ``Bird type NN'' label, with NN in 00--49. On NIH, we take the earliest finding keyword in Table~\ref{tab:nih_decision_keywords}; if a normality phrase such as ``no finding'', ``no abnormal'', or ``normal'' precedes every finding keyword, the reading is ``no finding''. Matching is case-insensitive. This first-reading rule is distinct from the any-target-finding rule used for NIH FD.

\begin{table}[ht]
  \centering
  \footnotesize
  \caption{\textbf{NIH finding keywords.} Entries include the lexical stems and synonyms used for deterministic matching. Normality phrases take precedence when they occur before all finding keywords.}
  \label{tab:nih_decision_keywords}
  \setlength{\tabcolsep}{3pt}
  \begin{tabular}{@{}p{0.32\columnwidth}p{0.62\columnwidth}@{}}
    \toprule
    Finding & Keywords \\
    \midrule
    Atelectasis & atelectasis \\
    Cardiomegaly & cardiomegaly, enlarged heart, enlarged cardiac \\
    Effusion & effusion \\
    Infiltration & infiltrat \\
    Mass & mass \\
    Nodule & nodul \\
    Pneumonia & pneumonia \\
    Pneumothorax & pneumothorax \\
    Consolidation & consolidat \\
    Edema & edema, oedema \\
    Emphysema & emphysema \\
    Fibrosis & fibrosis, fibrotic \\
    Pleural thickening & pleural thickening, thickening \\
    Hernia & hernia \\
    \bottomrule
  \end{tabular}
\end{table}

\paragraph{Decision-query prompts.}
The prompts below are applied separately to each state. The \{species list\} placeholder expands to all 500 specialist class names; angle-bracket fields specify output slots and are not filled with ground-truth predictions. DeViL uses its shared caption prompt rather than a decision question; TEXTER uses concept-image classification.
\begin{quote}\footnotesize
\textbf{Rosetta, iNaturalist and FunnyBirds:} What is the classifier's decision for this photograph?\par
\textbf{Rosetta, NIH:} What does the classifier read in this radiograph?\par
\textbf{Direct VLM, iNaturalist:} What is the classifier's decision for this photograph? Answer in exactly this form, filling every \textless{}...\textgreater{} from the photograph (do not copy the placeholders): `\textless{}species\textgreater{} (\textless{}confidence\textgreater{}, p=\textless{}probability\textgreater{}).' \textless{}species\textgreater{} must be one of the classifier's species: \{species list\}.\par
\textbf{Direct VLM, FunnyBirds:} What is the classifier's decision for this photograph? Answer in exactly this form, filling every \textless{}...\textgreater{} from the render (do not copy the placeholders): `Bird type \textless{}NN\textgreater{} (\textless{}confidence\textgreater{}, p=\textless{}probability\textgreater{}).' \textless{}NN\textgreater{} is one of the classifier's labels 00 to 49.\par
\textbf{Direct VLM, NIH:} What does the classifier read in this radiograph? Answer in exactly this form, filling every \textless{}...\textgreater{} from the radiograph (do not copy the placeholders): `\textless{}finding\textgreater{} (\textless{}confidence\textgreater{}, p=\textless{}probability\textgreater{}).' \textless{}finding\textgreater{} must be one of: atelectasis, cardiomegaly, pleural effusion, infiltration, a mass, a nodule, pneumonia, pneumothorax, consolidation, edema, emphysema, fibrosis, pleural thickening, a hernia, no finding.
\end{quote}

\subsection{Feature Diagnosis}
\label{sec:appendix_fd}

Feature diagnosis tests whether an explanation identifies the relevant visual evidence rather than a plausible class-level description. On iNaturalist and FunnyBirds, controlled interventions specify an edited attribute or removed part, and a paired control distinguishes feature-sensitive descriptions from repeated claims. NIH instead tests identification of radiologist-annotated findings on individual radiographs. All model calls are pointwise; neither image nor activation from the other state is available during generation.

\paragraph{Response protocol.}
Inputs are unchanged from Appendix~\ref{sec:appendix_eval_inputs}. Rosetta and Direct VLM use the feature questions below with generation prefixed by ``It has''. DeViL's existing caption and TEXTER's top-ten ranked concepts are evaluated without additional feature questions.

\paragraph{iNaturalist.}
The target $J^+$ is the edited photograph and the control $J^-$ is its unedited source. The reference feature $F$ is the attribute specified by the edit. A text-only Qwen3-VL-8B-Instruct judge evaluates whether the response names the same body part and the same color, pattern, or shape change. Rosetta, Direct VLM, and DeViL share the answer-judging prompt; TEXTER uses the list version below. The judge runs at temperature zero and returns one word; only \emph{yes} is a hit, while \emph{partial} and \emph{no} are not.

Let $H(J,F)$ indicate a feature hit for image $J$. The reported feature-difference score is
\begin{equation}
  \mathrm{FD}=\frac{1}{N}\sum_{i=1}^{N}
  H(J_i^+,F_i)\bigl[1-H(J_i^-,F_i)\bigr].
\end{equation}
This is the fraction of examples with a target hit and no control hit, not the subtraction of aggregate hit rates. Target-only and control-only rates are diagnostics and are not separate columns in Table~\ref{tab:main_results}.

\paragraph{FunnyBirds.}
The known intervention removes one of five parts: beak, eye, foot, tail, or wing. For Rosetta and Direct VLM, a hit requires the first named part to be the removed part. The part-removed render is $J^+$ and the complete render is $J^-$; their answers are scored with the same joint-event rule as above. DeViL captions and TEXTER concepts describe visible content instead of answering a missing-part question. Their judges therefore test whether the removed part is described as \emph{present}: a successful difference requires a hit on the complete render and no hit on the part-removed render. This reverses the target/control roles for presence-based descriptions without changing the underlying intervention. The DeViL judge returns \emph{yes} or \emph{no}; the TEXTER judge permits \emph{partial}, which is not a hit.

\paragraph{NIH ChestX-ray14.}
The target set $\mathcal{F}_i$ contains the radiologist-annotated findings that the specialist reads as positive on the test radiograph. FD is the raw target-hit rate, with no control-image requirement. For Rosetta, Direct VLM, and DeViL, case-insensitive keyword matching checks whether \emph{any} finding in $\mathcal{F}_i$ occurs anywhere in the response; this is distinct from the first-class parsing used for DR. Responses beginning with a normality statement such as ``no finding'', ``nothing'', or ``normal'' report no finding, and subsequent disease words are not counted. Annotation names are normalized to the finding vocabulary, including \emph{Effusion} to pleural effusion and \emph{Infiltrate} to infiltration. TEXTER uses the text-only judge on its top-ten list, once per target finding; any \emph{yes} constitutes a hit. The score is
\begin{equation}
  \mathrm{FD}_{\mathrm{NIH}}=\frac{1}{N}\sum_{i=1}^{N}
  \mathbf{1}\!\left[\exists F\in\mathcal{F}_i:\ H(J_i,F)=1\right].
\end{equation}
The judge settings and exact-match acceptance rule are the same as above. NIH sentence outputs use string matching, not an LLM judge.

\paragraph{Feature-query prompts.}
The following are the evaluation questions, distinct from baseline training-caption prompts. Placeholders in angle brackets describe the requested response format; the ``It has'' prefix is supplied for Rosetta and Direct VLM.
\begin{quote}\footnotesize
\textbf{Rosetta, iNaturalist and FunnyBirds:} Which visible feature of this animal stands out as unusual?\par
\textbf{Rosetta, NIH:} Which visible feature of this radiograph stands out as unusual?\par
\textbf{Direct VLM, iNaturalist:} Which visible feature of this animal stands out as unusual? Answer with one sentence in the form `It has \textless{}visual feature\textgreater{}, which a typical \textless{}species\textgreater{} does not have.' with \textless{}visual feature\textgreater{} filled in from the photograph.\par
\textbf{Direct VLM, FunnyBirds:} Which visible feature of this animal stands out as unusual? Answer with one sentence in the form `It has no \textless{}part\textgreater{}, which a typical Bird type \textless{}NN\textgreater{} has.' where \textless{}part\textgreater{} is one of: beak, eye, foot, tail, wing.\par
\textbf{Direct VLM, NIH:} Which visible feature of this radiograph stands out as unusual? Answer with one sentence in the form `It has \textless{}finding\textgreater{}.' where \textless{}finding\textgreater{} is one of: atelectasis, cardiomegaly, pleural effusion, infiltration, a mass, a nodule, pneumonia, pneumothorax, consolidation, edema, emphysema, fibrosis, pleural thickening, a hernia, no finding.\par
\textbf{DeViL, all datasets:} Write a caption for this image.
\end{quote}

\paragraph{Feature-matching prompts.}
Here \{gold\} is the reference edit feature, removed part, or annotated finding; \{pred\} and \{cap\} are generated text, and \{lst\} is the top-ten concept list. The judge receives text only, not images or specialist activations.
\begin{quote}\footnotesize
\textbf{iNaturalist, Rosetta / Direct VLM / DeViL:} A photo editor was asked to add this feature to an animal photo: ``\{gold\}''. A model was asked what stands out as unusual about the animal in a photo and answered: ``\{pred\}''. Does the answer name that visual feature (same body part and same kind of change: colour / pattern / shape)? Answer exactly one word: yes, partial, or no.\par
\textbf{iNaturalist, TEXTER:} A feature-attribution tool explained an image classifier's decision with this ranked list of visual concepts: ``\{lst\}''. A photo editor was asked to add this feature to an animal photo: ``\{gold\}''. Does any concept in the list name the same visual feature (same body part and same kind of change: colour / pattern / shape)? Answer exactly one word: yes, partial, or no.\par
\textbf{FunnyBirds, DeViL:} A captioning tool described a rendered toy bird as: ``\{cap\}''. According to this caption, does the bird have a visible \{gold\}? Answer exactly one word: yes or no.\par
\textbf{FunnyBirds, TEXTER:} A feature-attribution tool explained an image classifier's decision with this ranked list of visual concepts: ``\{lst\}''. Does any concept in the list refer to the bird's \{gold\} (in any wording, e.g. its colour or shape)? Answer exactly one word: yes, partial, or no.\par
\textbf{NIH, TEXTER:} A feature-attribution tool explained an image classifier's decision with this ranked list of visual concepts: ``\{lst\}''. Does any concept in the list describe the chest-radiograph finding ``\{gold\}'' (its name or its typical radiographic appearance)? Answer exactly one word: yes, partial, or no.
\end{quote}

\subsection{Hallucination Detection}
\label{sec:appendix_hd}
We evaluate only pairs for which the specialist's decision is unchanged. No separate change question is asked: we reuse the two independent decision readouts $d(I)$ and $d(I')$ from Appendix~\ref{sec:appendix_dr}. Differing readouts constitute a fabricated change. Table~\ref{tab:main_results} reports the fabrication rate, where lower is better:
\begin{equation}
  \mathrm{Fab}=\Pr\bigl[d(I)\ne d(I')\mid f(I)=f(I')\bigr].
\end{equation}
The preserved subsets contain 601 ViT and 1,164 ResNet iNaturalist pairs, 600 pairs per FunnyBirds specialist, and 400 negative test cases per NIH specialist. On NIH, fabrication means that the negative test image and its normal reference receive different decoded readings. Fabrication measures inconsistency, not class accuracy: two identical but wrong decoded labels do not count as fabrication, while one correct and one incorrect label do. These comparisons use the same parsed text decisions for Rosetta, Direct VLM, and DeViL, and independently classified concept images for TEXTER

\begin{revisionblock}
\subsection{MIMIC-CXR Transfer Evaluation}
\label{sec:appendix_mimic_eval}

\paragraph{Evaluation-only subset.}
We evaluate on a MIMIC-CXR~\cite{johnson2019mimiccxr} test subset containing 4,596 radiographs at $512\times512$ resolution, each accompanied by a report. MIMIC-CXR images and reports are used only for evaluation; all specialist and bridge training uses NIH ChestX-ray14. The evaluation excludes lateral views and requires usable report annotations, yielding 4,595 eligible images; one image lacks usable annotations. The subset provides neither structured finding labels nor bounding boxes, patient identifiers, or study identifiers.

\paragraph{Decision and feature targets.}
For decision readout and fabrication, we apply the NIH-trained ViT-S/16 specialist with its unchanged 14-finding vocabulary and NIH-calibrated thresholds. The primary reading follows Appendix~\ref{sec:appendix_eval_inputs}. Of the 4,595 eligible images, the specialist reads 3,064 (66.7\%) as positive for at least one finding and 1,531 as negative for all findings. These are specialist decisions, not estimates of clinical disease prevalence or specialist accuracy.

For FD, MedGemma-27B extracts explicitly present abnormalities and their locations from the reports. Extraction covers the lungs, pleura, heart, and mediastinum, excluding devices, skeletal findings, and negated abnormalities. The resulting targets are free-text descriptions and are not restricted to the specialist's 14 labels. This produces 813 reports without extracted abnormalities and 3,782 with abnormalities. Unlike NIH's radiologist-annotated FD subset, MIMIC-CXR therefore uses model-extracted report targets rather than bounding-box annotations. The medical comparison reports the raw target-finding hit rate, without subtracting or conditioning on reference-image hits.

\paragraph{Sampling and normal references.}
With random seed 0, we sample 400 specialist-positive and 400 specialist-negative images for decision readout, and average accuracy across these two groups. Fabrication is measured only on the 400 negative cases by comparing each decoded reading with an independently decoded normal reference. The reference pool contains 403 images whose reports have no extracted abnormalities and whose specialist probabilities satisfy $p_c<0.7\tau_c$ for every finding. Random reference assignment uses 383 distinct reference images. Since patient and study identifiers are unavailable, different-patient reference pairing cannot be verified for this subset.

The FD pool consists of 2,836 specialist-positive images with report-extracted abnormalities, from which we sample 400 cases. Of these, 377 also occur in the positive decision-readout subset. The two metrics thus use overlapping evaluation images, not independent cohorts.

\paragraph{Finding coverage.}
Among the 400 FD cases, the specialist's primary readings are atelectasis (146), effusion (80), infiltration (79), cardiomegaly (56), consolidation (10), mass (10), nodule (7), emphysema (6), and pleural thickening, edema, or fibrosis (6 combined). The four most common readings account for 90.3\% of cases. Report targets are multi-finding, with a mean of 3.5 and a maximum of 12 abnormalities per image. Common extracted findings include pleural effusion (214 cases, combining singular and plural forms), atelectasis (121), cardiomegaly (83), pulmonary edema (66), opacity (43), consolidation (38), and pneumothorax (22). This distinction between primary specialist readings and multi-finding report targets is important when interpreting DR and FD together.
\end{revisionblock}

\begin{revisionblock}
\subsection{Medical Baselines and Specialist Performance}
\label{sec:appendix_medical_baselines}

\paragraph{Medical VLM baselines.}
We evaluate MedGemma-4B and MedGemma-27B~\cite{sellergren2025medgemma}, and CheXagent-2-3B~\cite{chen2024chexagent}, which read radiographs directly without specialist access. The checkpoints are \texttt{google/\allowbreak medgemma-4b-it} (revision \texttt{290cda5}), \texttt{google/\allowbreak medgemma-27b-it} (\texttt{2d3e00e}), and \texttt{StanfordAIMI/\allowbreak CheXagent-2-3b} (\texttt{8f19b53}), respectively. Each model uses its own vision encoder and chat template: the Gemma-3 template without a system prompt for MedGemma, and the released template with its default system prompt for CheXagent. Decoding is greedy with at most 60 new tokens. Evaluation items, reference radiographs, and scoring are identical to those used for Rosetta.

\paragraph{Evaluation prompts.}
The decision prompt, used for DR and the independent readouts underlying fabrication, is:
\begin{quote}\small
What does the classifier read in this radiograph? Answer in exactly this form, filling every \textless{}...\textgreater{} from the radiograph (do not copy the placeholders): `\textless{}finding\textgreater{} (\textless{}confidence\textgreater{}, p=\textless{}probability\textgreater{}).' \textless{}finding\textgreater{} must be one of: $\mathcal{V}$.
\end{quote}
The feature-diagnosis prompt is:
\begin{quote}\small
Which visible feature of this radiograph stands out as unusual? Answer with one sentence in the form `It has \textless{}finding\textgreater{}.' where \textless{}finding\textgreater{} is one of: $\mathcal{V}$.
\end{quote}
For FD, generation is prefixed by ``It has''. In both prompts, $\mathcal{V}$ is expanded to the specialist's label vocabulary: atelectasis, cardiomegaly, pleural effusion, infiltration, a mass, a nodule, pneumonia, pneumothorax, consolidation, edema, emphysema, fibrosis, pleural thickening, a hernia, no finding.

\paragraph{Specialist performance.}
On the official NIH ChestX-ray14 test list (25,596 radiographs), the frozen ViT-S/16 and ResNet-50 specialists achieve macro AUROCs of 0.793 and 0.732 over the 14 findings. Since the MIMIC-CXR subset lacks structured labels, we instead measure agreement with report-derived targets. Against report-level normal/abnormal status extracted by MedGemma-27B on 4,595 frontal radiographs, ViT-S/16 achieves 75.1\% sensitivity and 72.1\% specificity; ResNet-50 achieves 82.7\% and 65.6\%, respectively. On the 400-case FD evaluations, the specialist's primary finding is supported by the report in 81.0\% of cases for ViT-S/16 and 70.0\% for ResNet-50. These report-agreement measurements are distinct from validation against independently adjudicated clinical labels. DR and fabrication assess readout of the specialist's behavior, not its clinical correctness.

\paragraph{Potential pretraining overlap.}
Our specialist and bridge training uses only NIH training radiographs, excluding the NIH test set and all MIMIC-CXR data. The medical VLMs have different dataset exposure. The MedGemma model cards (\href{https://huggingface.co/google/medgemma-4b-it}{4B}, \href{https://huggingface.co/google/medgemma-27b-it}{27B}) list MIMIC-CXR as training data and, for the 27B model, the MIMIC-derived Chest ImaGenome dataset, without specifying the split in those lists. ChestX-ray14 appears as an evaluation dataset, not in their listed training sources. CheXagent's CheXinstruct training sources include ChestX-ray14 and MIMIC-CXR; its authors report following official or established dataset splits~\cite{chen2024chexagent}. Our MIMIC-CXR subset lacks study identifiers, preventing an independent sample-level overlap audit. Dataset-level exposure does not establish test-sample leakage, but these comparisons should not be interpreted as demonstrating out-of-distribution generalization for the medical VLMs. Our exclusion statement concerns specialist and bridge training, not the frozen readers' pretraining corpora.
\end{revisionblock}

\section{Baseline Training}
\label{sec:appendix_baseline_training}

We describe the learned components and supervision used to adapt TEXTER and DeViL to our frozen specialists. Evaluation inputs, output parsing, prompts, and metrics are consolidated in Appendix~\ref{sec:appendix_benchmarks}.

\subsection{TEXTER}
\label{sec:appendix_texter}

TEXTER~\cite{yamauchi2026texter} requires two auxiliary learned components: a TopK sparse autoencoder (SAE) on specialist features and a linear aligner to CLIP image space. We train these using the released implementation, with our specialist as the frozen visual backbone, and construct the candidate concept bank with open language and vision-language models.

\paragraph{Features and auxiliary training.}
On iNaturalist ViT-S/16, the feature is the 384-dimensional class token after final normalization; the classification head is the specialist's own. Both auxiliary models are trained on 12,000 photographs disjoint from evaluation. The aligner maps to CLIP ViT-B/16 image embeddings and is trained for five epochs using the released training procedure. The SAE has 3,072 units ($8\times$ expansion), with 307 (10\%) active per input, and is trained for 20 epochs with reconstruction mean-squared error. The specialist remains frozen. Images use the main experiment's preprocessing. Other backbones are substituted into the same pipeline.

\paragraph{Concept bank.}
The original method uses GPT-3.5-turbo for class-level concepts and Qwen2.5-VL-7B for image-level concepts. For the results in Table~\ref{tab:main_results}, we instead build separate banks with locally hosted Qwen2.5-VL-3B and Gemma-3-4B, retaining the released prompts and otherwise using the same TEXTER pipeline. Three text-only samples give approximately 100 deduplicated class-level concepts per class; the image-conditioned prompt adds approximately 40 per image. The lists are merged and deduplicated.

\paragraph{Concept-generation prompts.}
The authors' class-level instructions are reproduced below. Its example asks for a lemur and lists ``long tail,'' ``large eyes,'' ``gray fur,'' ``trees,'' ``branches,'' and ``forest.'' The image-level prompt uses the same guidelines, except that the first becomes ``Generate DETAILED and SPECIFIC concepts that can apply to this image.'' Its koi-fish example lists ``bright orange scales,'' ``curved tail fin,'' ``spotted pattern,'' ``long body,'' ``pointed snout,'' and ``water surface.''
\begin{quote}\footnotesize
Important guidelines for generating visual concepts:\\
1. Generate GENERAL concepts that can apply to many different photos of the same object type\\
2. Include both OBJECT features (e.g., shape, color, parts) AND CONTEXT features (e.g., background, environment, setting)\\
3. Focus on features that are commonly visible and distinguishable\\
4. Keep concepts short and specific (1-3 words)\\
5. DO NOT include class names or object names directly (e.g., avoid ``shark cage'' for shark images, use ``metal bars'' instead)\\[3pt]
Q: What are useful visual features for distinguishing a \{class\_name\} in a photo?\\
A: There are several useful visual features to tell there is a \{class\_name\} in a photo. Generate approximately 40 visual concepts, one per line, each 1-3 words:
\end{quote}
The image-conditioned question, with the image supplied to the VLM, is: ``Look at this image carefully. Based on what you can actually see in the image, identify useful visual features that help distinguish this as a \{class\_name\}.'' Its answer prefix is: ``There are several useful visual features to tell there is a \{class\_name\} in a photo. Generate approximately 40 visual concepts, one per line, each 1-3 words:''

\subsection{DeViL}
\label{sec:appendix_devil}

DeViL~\cite{dani2023devil} learns to translate intermediate vision features into natural-language descriptions from image--caption supervision. Our adaptation uses the released implementation with our specialists as frozen visual backbones and Qwen2.5-VL-3B or Gemma-3-4B as the frozen language decoder.

\paragraph{Caption supervision.}
Captions are generated for the bridge's training images. The specialist predicts a label: the top-1 species on iNaturalist, top-1 ``Bird type NN'' on FunnyBirds, and the finding with the largest probability-to-threshold ratio on NIH (``No finding'' if none passes its threshold). A VLM then sees the image and the label in the prompt, without being told about the classifier. ViT and ResNet-50 share a caption when they predict the same label for an image. Generation uses temperature 0.2, top-$p$ 0.9, and at most 64 tokens; only the first line is kept. Captions that do not start with the label are prefixed with it (10 iNaturalist cases, none in the other datasets). The 30,000 NIH images comprise all 5,368 second-stage images and a random subset of the 83,002 first-stage training images.

\paragraph{Training.}
We replace the original visual backbone with each frozen specialist, use features from all available layers, and train the translation transformer for up to 30,000 steps with early stopping. It maps specialist features to ten prefix tokens for the frozen decoder. Spatial feature dropout uses an equivalent masked-averaging implementation. Neither the specialist nor the language decoder is updated.

\paragraph{Caption-generation prompts.}
The prompts below are reproduced with their label placeholders. Their decision-prefixed output distinguishes this adaptation from generic image captioning.
\begin{quote}\footnotesize
\textbf{iNaturalist:} This is a \{label\}. Write a caption for this photograph from what you can see in it: one sentence of at most 25 words. Start with ``\{label\}'', then describe its most distinctive visible features (colours, patterns, body shape). Output only the caption.\par
\textbf{FunnyBirds:} This toy bird is a \{label\}. Write a caption for this rendered image from what you can see in it: one sentence of at most 30 words. Start with ``\{label\}'', then describe the visible body parts (beak, eyes, feet, tail, wings) with their colours and shapes; if one of these parts is missing, say which one. Output only the caption.\par
\textbf{NIH:} This frontal chest radiograph shows \{label in lower case\}. Write a caption for it from what you can see in it: one sentence of at most 25 words. Start with ``\{label\}'', then say where it is and what it looks like. Output only the caption.
\end{quote}

\begin{revisionblock}
\section{NIH Training-Data Curation}
\label{sec:appendix_nih_curation}

\paragraph{Edit generation.}
We use InstructX2X~\cite{min2025instructx2x}, an InstructPix2Pix-based editor with regional heatmap guidance, to add or remove seven NIH findings: atelectasis, cardiomegaly, consolidation, edema, effusion, pneumonia, and pneumothorax. Lung Opacity, the editor's eighth supported finding, is excluded because it is not among the NIH labels. Sources are drawn exclusively from the 77,634-image training portion of the official NIH train\_val list; no official test image is used. We generate 400 pairs per finding and direction, yielding 5,600 pairs from 5,213 distinct source radiographs. Instructions take the form ``Add the finding of \{finding\}'' or ``Remove the finding of \{finding\}''. Generation uses 512-pixel resolution, text guidance 7.5, image guidance 1.5, and mask threshold 0.1.

\paragraph{Source selection and acceptance.}
Source selection follows the specialist's predictions, not report labels. For addition, we select target-negative images with target probability between 0.2 times the finding-specific threshold and the threshold itself. This focuses editing on near-threshold cases; an initial trial on 172 strongly negative sources produced no flips. For removal, we sample randomly from the 3,000 images with the highest target-finding probabilities. We re-evaluate both frames at the specialist's 224-pixel input resolution and discard sources whose re-read target decision is inconsistent with the intended direction. Among the remaining pairs, we retain either a target-decision flip or a preserved target decision with an absolute probability change of at least 0.05. ResNet-50 reuses the same 5,600 generated pairs, with its own predictions and filtering, rather than a separately generated dataset.

\begin{table}[ht]
  \revisioncolor
  \centering
  \footnotesize
  \caption{\revision{\textbf{NIH training-edit filtering.} Counts refer to source--edit pairs; the retained frames are used only for training.}}
  \label{tab:nih_training_edits}
  \setlength{\tabcolsep}{3pt}
  \begin{tabular*}{\linewidth}{@{\extracolsep{\fill}}lrr@{}}
    \toprule
    Pair category & ViT-S/16 & ResNet-50 \\
    \midrule
    Generated & 5,600 & 5,600 \\
    Rejected: no flip, $|\Delta p|<0.05$ & 2,471 & 2,988 \\
    Rejected: source-side mismatch & 445 & 599 \\
    \midrule
    Retained: target-decision flip & 1,502 & 1,126 \\
    Retained: preserved decision & 1,182 & 887 \\
    \textbf{Total retained pairs} & \textbf{2,684} & \textbf{2,013} \\
    Total retained frames & 5,368 & 4,026 \\
    \bottomrule
  \end{tabular*}
\end{table}

Acceptance is finding-dependent. For ViT-S/16, the retained totals are 601 effusion, 526 pneumothorax, 463 atelectasis, 442 consolidation, 321 cardiomegaly, 232 edema, and 99 pneumonia pairs. Addition produces only nine edema flips and one pneumonia flip; the retained training set is therefore not balanced across findings or directions.

\paragraph{Training supervision and sampling.}
Both source and edited frames enter the edit-derived frame pool, from which 16\% of training samples are drawn. This sampling probability differs from the pool's fraction of stored supervision rows. For ViT-S/16, the training corpus contains 289,863 rows, including 18,510 edit-derived rows (6.4\%): 5,368 decision responses, 5,368 captions, 2,718 top-four responses, 3,554 feature responses, and 1,502 counterfactual responses. Feature supervision describes the finding-present frame with ``It has \{finding\}'' together with the specialist's reading; a finding-absent frame read as normal receives ``Nothing stands out''. Counterfactual responses are constructed only for decision-flipping pairs, for example, ``Without \{finding\} it would read negative for \{finding\}''. The editor's saved guidance heatmaps are not used in the current readout training.
\end{revisionblock}

\clearpage
\onecolumn
\section{Additional Image-Editing Examples}
\label{sec:appendix_additional_edits}

\subsection{iNaturalist: Instruction-Guided Edits}
\label{sec:appendix_additional_inat_edits}
\begin{figure}[!ht]
  \centering
  \includegraphics[width=0.98\linewidth]{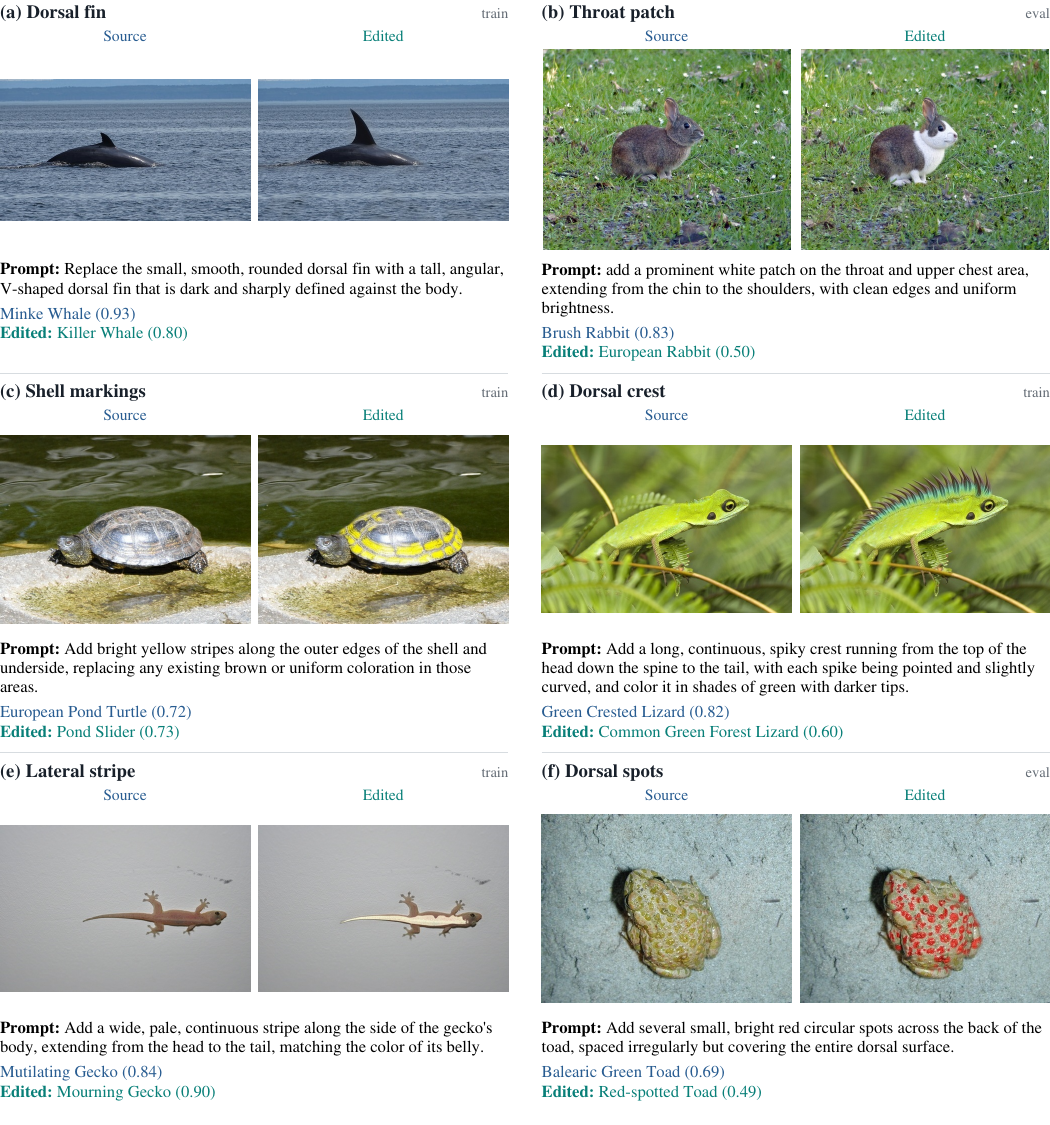}
  \caption{\textbf{Selected FLUX.1 Kontext edits on iNaturalist.} Each panel shows the full source and edited photographs, the editor's verbatim instruction, and the ViT-S/16 top-1 prediction with its probability. Labels at the upper right identify the training or evaluation pool. Selected for visual clarity, the examples illustrate changes to shape, markings, and color and their effects on the specialist's measured prediction.}
  \label{fig:appendix_additional_inat_edits}
\end{figure}

\clearpage
\subsection{NIH: Finding-Directed Training Edits}
\label{sec:appendix_additional_nih_edits}
\begin{figure}[!ht]
  \centering
  \includegraphics[width=0.98\linewidth]{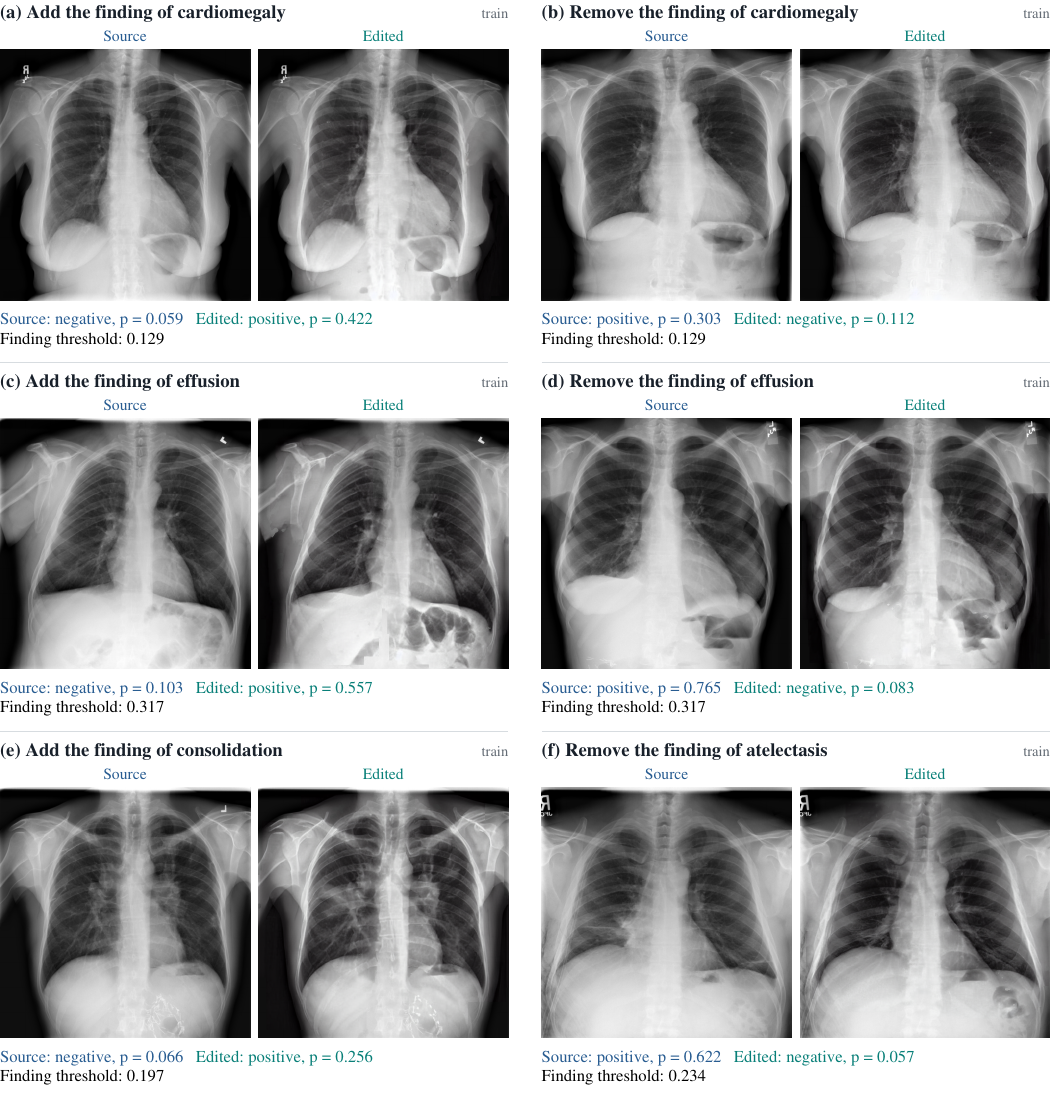}
  \caption{\textbf{Selected InstructX2X training edits on NIH ChestX-ray14.} Panel headings give the edit instructions. Below each pair, we report the ViT-S/16 probability of the targeted finding and its fixed decision threshold; positive and negative refer only to that finding's thresholded prediction. Both addition and removal examples cross the corresponding threshold. All examples come from the training-edit pool, not the unedited medical evaluation sets. The radiographs are displayed without additional retouching. These synthetic edits have not been reviewed by a radiologist; threshold crossings describe specialist behavior, not verified clinical changes.}
  \label{fig:appendix_additional_nih_edits}
\end{figure}

\clearpage
\subsection{FunnyBirds: Controlled Part Removal}
\label{sec:appendix_additional_funnybirds_edits}
\begin{figure}[!ht]
  \centering
  \includegraphics[width=0.98\linewidth]{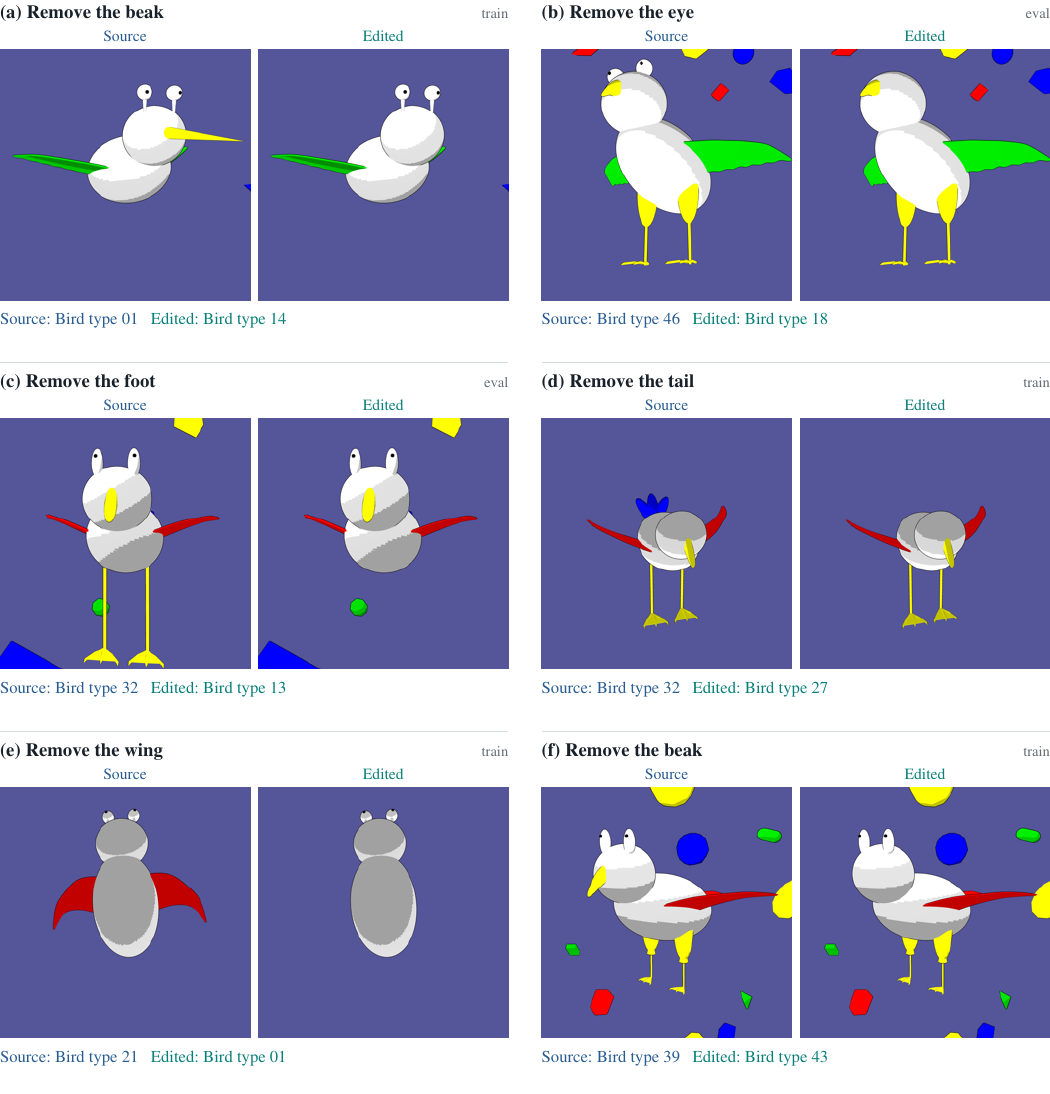}
  \caption{\textbf{Selected single-part interventions on FunnyBirds.} Each source render is paired with a render in which the named part is removed, while the remaining scene is retained. The examples cover all five part types: beak, eye, foot, tail, and wing. Labels below the images report the ViT-B/16 prediction before and after removal; upper-right labels identify the training or evaluation pool. All displayed interventions change the specialist's predicted class.}
  \label{fig:appendix_additional_funnybirds_edits}
\end{figure}

\clearpage
\section{Additional Readout Examples}
\label{sec:appendix_additional_inference}

\subsection{iNaturalist}
\label{sec:appendix_inference_inat}
\begin{figure}[!ht]
  \centering
  \includegraphics[width=0.92\linewidth]{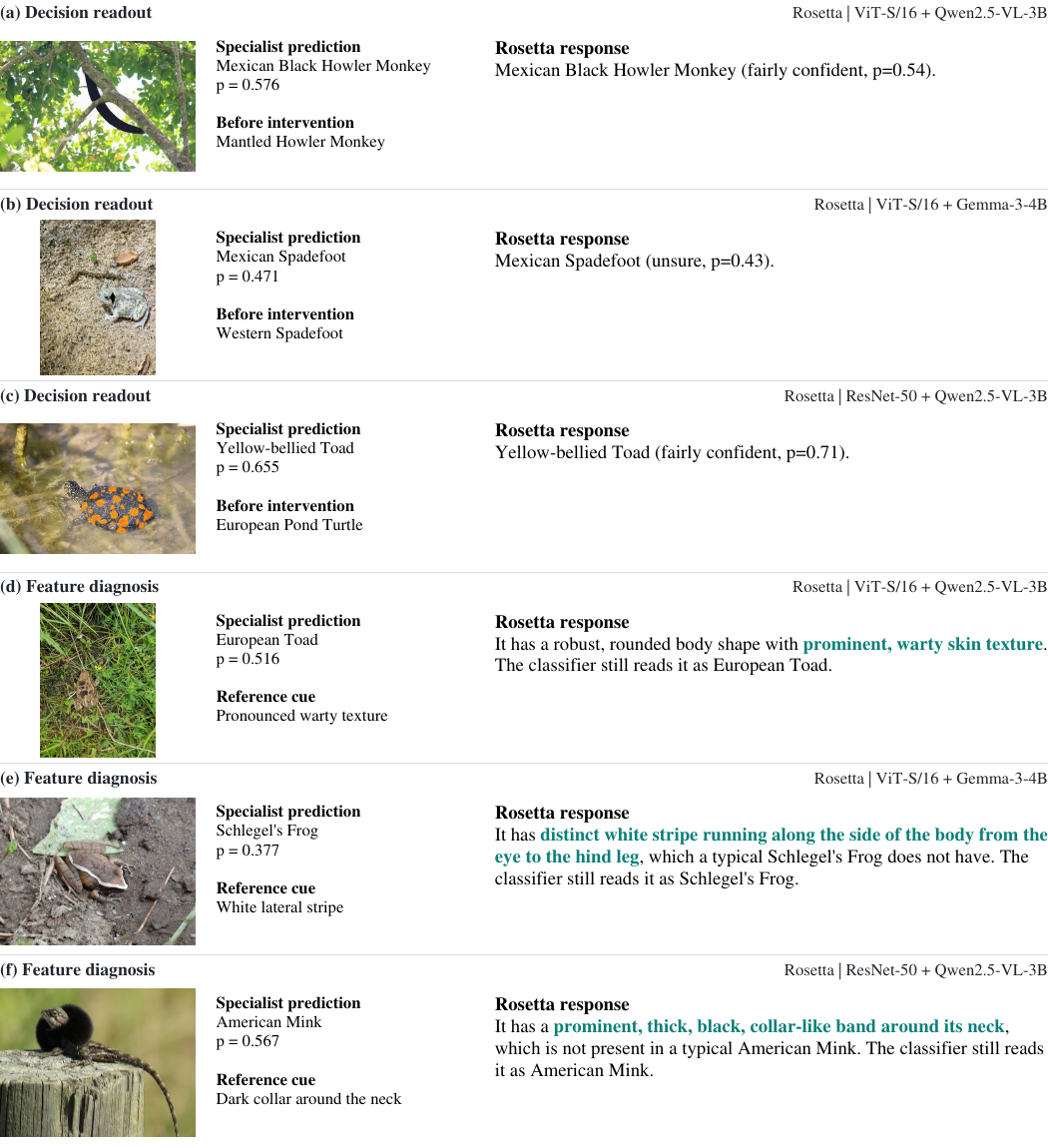}
  \caption{\textbf{Selected pointwise readouts on iNaturalist.} Rows (a)--(c) show decision readout; (d)--(f) show feature diagnosis with the \emph{It has} prefix. Responses are verbatim and use only the displayed image's specialist activations. Teal marks the recovered cue. Reference probabilities are measured; response probabilities are generated estimates. Row (d) is a preserved-decision example outside the changed-decision FD subset.}
  \label{fig:appendix_inference_inat}
\end{figure}

\clearpage
\subsection{FunnyBirds}
\label{sec:appendix_inference_funnybirds}
\begin{figure}[!ht]
  \centering
  \includegraphics[width=0.96\linewidth]{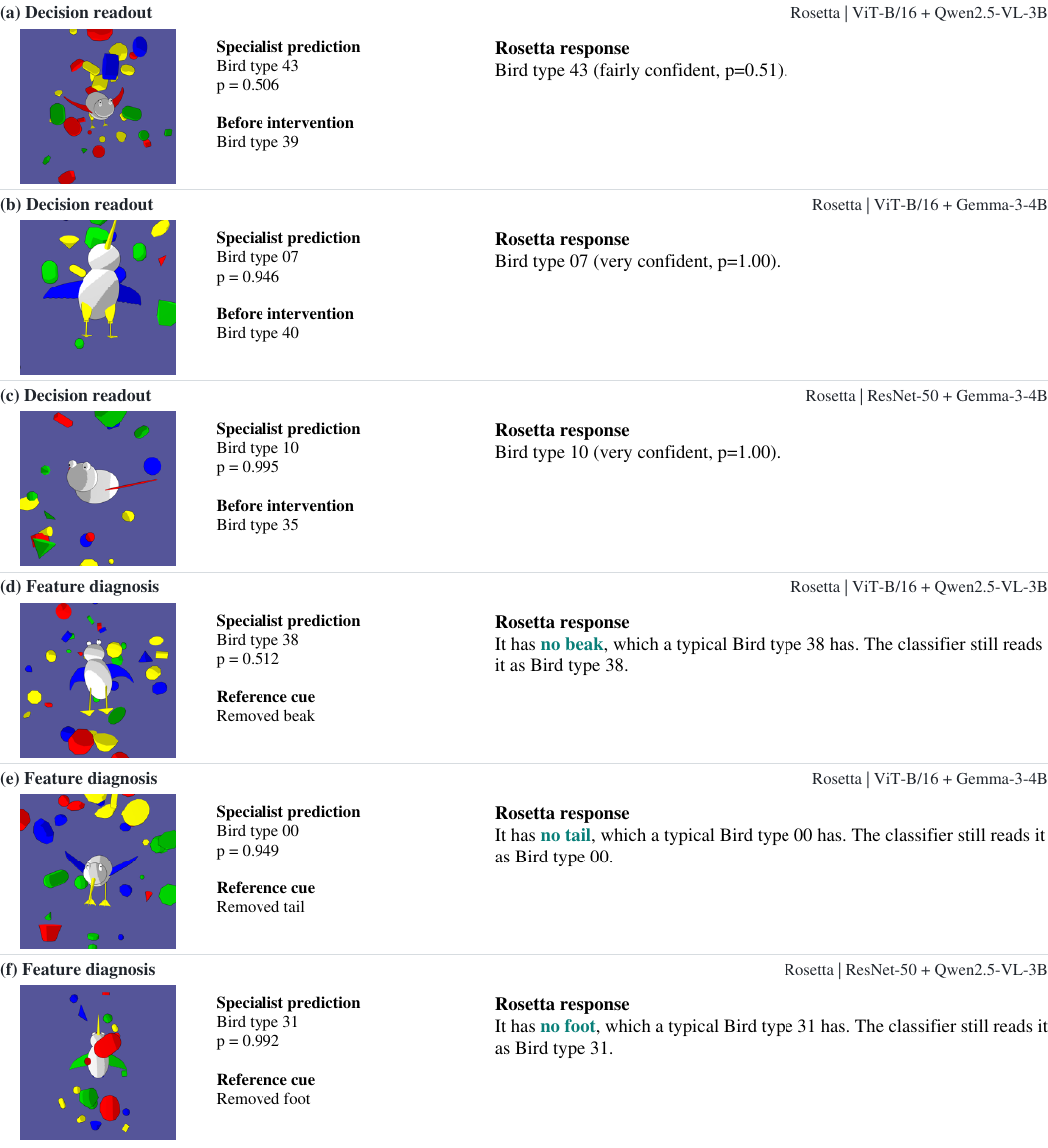}
  \caption{\textbf{Selected pointwise readouts on FunnyBirds.} The displayed render has one part removed. Decision responses in (a)--(c) recover the specialist's post-intervention class. Feature responses in (d)--(f) identify the missing beak, tail, or foot. Responses are verbatim; highlighted phrases identify the removed part. Each query uses the displayed state's activations alone. Reference probabilities are measured; response probabilities are generated estimates.}
  \label{fig:appendix_inference_funnybirds}
\end{figure}

\clearpage
\subsection{NIH ChestX-ray14}
\label{sec:appendix_inference_nih}
\begin{figure}[!ht]
  \centering
  \includegraphics[width=0.96\linewidth]{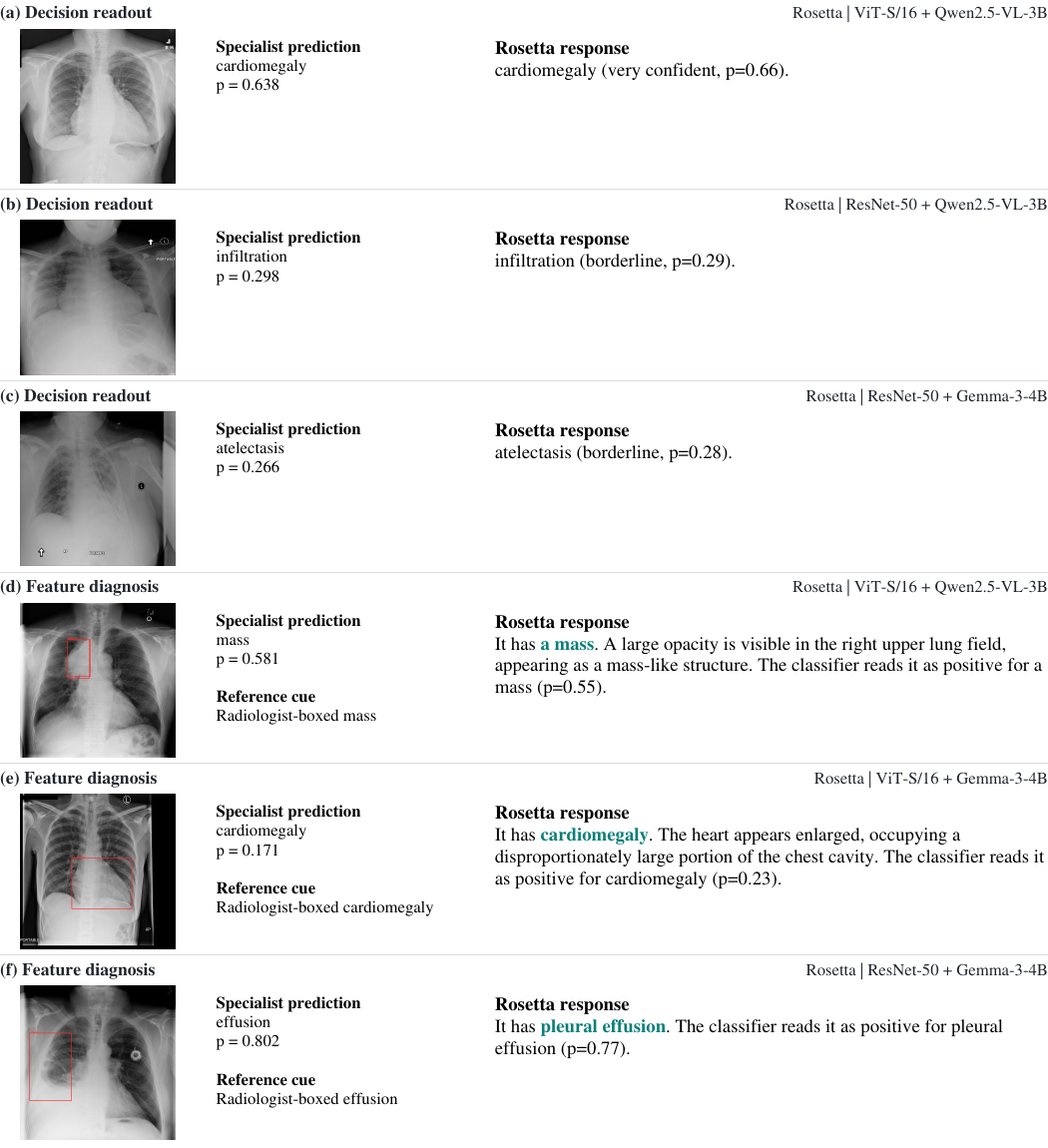}
  \caption{\textbf{Selected pointwise readouts on unedited NIH test radiographs.} Rows (a)--(c) recover the specialist's primary finding; rows (d)--(f) identify a radiologist-boxed finding. Red boxes show dataset annotations for visualization. All responses are verbatim and use only the individual radiograph's specialist activations. The reference column contains measured specialist probabilities; probabilities stated in responses are generated estimates. Examples are selected by checking the named finding and, where stated, laterality against the annotations.}
  \label{fig:appendix_inference_nih}
\end{figure}

\clearpage
\section{Layer-wise Readout Analysis}
\label{sec:appendix_layerwise_readout}

\begin{figure}[!ht]
  \centering
  \includegraphics[width=\linewidth]{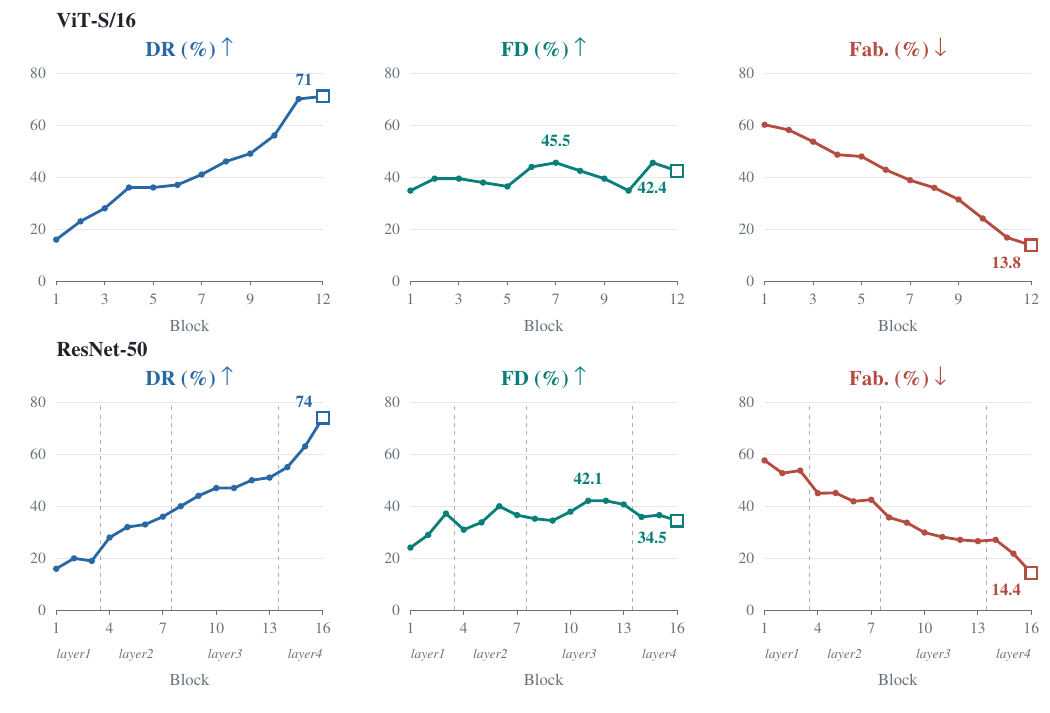}
  \caption{\textbf{Layer-wise readout on iNaturalist with Qwen2.5-VL-3B.} Decision readout (DR) and feature diagnosis (FD) are higher-is-better; fabrication rate (Fab.) is lower-is-better. All scores are percentages. Squares mark the final block, and dashed vertical lines mark ResNet-50 stage boundaries. Deeper states yield more accurate and stable decision readouts, whereas feature diagnosis varies non-monotonically with depth.}
  \label{fig:appendix_layerwise_readout}
\end{figure}

\paragraph{Decision readout improves with depth.}
For ViT-S/16, DR increases from 16\% at the first block to 71\% at the last, while fabrication falls from 60.1\% to 13.8\%. ResNet-50 shows the same overall trend: DR rises from 16\% to 74\%, and fabrication decreases from 57.6\% to 14.4\%. Thus, later states support both more accurate recovery of the specialist's decision and more stable readouts on decision-preserving pairs.

\paragraph{Feature diagnosis has a different depth profile.}
FD does not improve monotonically with depth. ViT-S/16 reaches 45.5\% at blocks 7 and 11, compared with 42.4\% at the final block. ResNet-50 reaches 42.1\% at blocks 11 and 12, compared with 34.5\% at the final block. Readout depth is therefore task-dependent: the final state favors decision recovery and stability, while intermediate states can provide stronger feature diagnosis.

\end{document}